\documentclass[11pt]{article}

\usepackage[final]{acl}

\usepackage{times}
\usepackage{latexsym}

\usepackage[T1]{fontenc}

\usepackage[utf8]{inputenc}

\usepackage{microtype}

\usepackage{inconsolata}

\usepackage{graphicx}
\usepackage{booktabs}
\usepackage{multicol}
\usepackage{multirow}
\usepackage{makecell}
\usepackage{subcaption}
\usepackage{caption}
\usepackage{amssymb}
\usepackage{bbding}
\usepackage{oplotsymbl}
\usepackage{colortbl}
\usepackage{enumitem}
\usepackage{calc}
\usepackage{balance}
\usepackage[most]{tcolorbox}

\newtcolorbox{resultbox}[1][]{%
    colback=black!3,
    colframe=black!3,
    notitle,
    sharp corners,
    borderline west={2pt}{0pt}{gray!80!black},
    enhanced,
    breakable,
    boxsep=0pt,
    left=4pt,right=2pt,top=2pt,bottom=2pt,
    }
\newcommand*\emptycirc[1][1ex]{\tikz\draw (0,0) circle (#1);} 
\newcommand*\halfcirc[1][1ex]{%
  \begin{tikzpicture}
  \draw[fill] (0,0)-- (90:#1) arc (90:270:#1) -- cycle ;
  \draw (0,0) circle (#1);
  \end{tikzpicture}}
\newcommand*\fullcirc[1][1ex]{\tikz\fill (0,0) circle (#1);}

\title{SPEAR: Span-focused and Persona-Enhanced AI Text Detection}

\author{Alphaeus Dmonte\textsuperscript{1}, Shomir Wilson\textsuperscript{2}, Marcos Zampieri\textsuperscript{1} \\ 
  \textsuperscript{1}George Mason University, USA,  
 \textsuperscript{2}Pennsylvania State University, USA \\
  \texttt{admonte@gmu.edu} \\
}

\begin{document}
\maketitle

\begin{abstract}
    The extensive use of large language models (LLMs) for writing assistance has blurred the boundary between human and AI-generated text, creating a growing challenge for robust and generalizable AI-text detection. Existing AI detection datasets include text generated by multiple LLMs using prompting strategies, yet they largely fail to reflect real-world scenarios of human-AI collaboration. 
    To address this gap, we introduce {\bf S}pan-focused and {\bf P}ersona-{\bf E}nhanced {\bf A}I {\bf R}ecognition ({\bf SPEAR}), a dataset that includes text generated with genre-specific personas, and human-AI text with span-level AI paraphrasing, simulating real-world AI-assisted writing. We use this dataset to analyze the influence of persona-enhanced and human-AI text on AI detectors, and evaluate the models on AI-text spans identification tasks. Results indicate that existing language models are ineffective at identifying AI-generated spans, and the effects of persona-enhanced and human-AI text on AI detectors vary across genres. The results highlight the importance of persona-enhanced training examples and span-level annotations in building detection models suitable for real-world AI-assisted text. 
\end{abstract}

\section{Introduction}
\label{sec:introduction}

LLMs have shown exceptional capabilities in several NLP tasks including text generation. Models such as GPT-5, Grok, Llama, and Gemini are used as assistive tools in creative writing, news reporting, and academic writing~\cite{liang2024controllable, liang2025widespread}. Recent research has shown two scenarios of AI-assisted writing: span or sentence-level replacement of human-written text and assigning a specific role to an LLM to produce text. With span-level replacement, text is produced by modifying or replacing specific portions of human-written text without changing the surrounding context and structure~\cite{zeng2024detecting, zeng2024towards}. Text generated using such approach has improved coherence and clarity~\cite{zhang2024llm}. AI-assisted writing has also been prevalent in several domains where users routinely condition LLMs on domain-specific roles and expertise to generate contextually appropriate content~\cite{tseng2024two, white2023prompt, liang2025widespread}. Detecting such text is especially important for studying human-AI writing collaboration at scale where AI assistive tools are increasingly being used. This requires the development of robust AI detectors that can accurately identify real-world AI-assisted text production \cite{huang2026multimodal}.

Existing AI-text detection datasets include text generated using multiple LLMs, different prompting strategies and sampling techniques, and spanning several domains. This enables evaluation of detectors' generalizability across dimensions like LLMs, prompting strategies, and domains~\cite{wu2025survey, ahmad2026human}. The datasets primarily include human and AI-generated text, with token and sentence-level human-AI collaborative text in a few datasets~\cite{ta2025faid, zhang2024llm}. Additionally, most AI-detectors distinguish between human and AI-generated text with human-AI label occasionally used. A few works further study the task of boundary detection from hybrid text that follow a predefined structure like HM, MH, or HMH, where H represents human-written sentences and M represents AI-generated sentences~\cite{wang2023seqxgpt, zeng2024towards}.

\begin{table*}[!ht]
    \centering
    \resizebox{\textwidth}{!}{
    \begin{tabular}{lccccc}
    \toprule
         {\bf Dataset} & {\bf Multi-LLMs} & {\bf Multi-domain} & {\bf Persona-based} & {\bf Human-AI hybrid} & {\bf Span-level annotations} \\
         \midrule
         TriBERT~\cite{zeng2024towards} & \scalebox{0.7}\emptycirc & \scalebox{0.7}\emptycirc & \scalebox{0.7}\emptycirc & \scalebox{0.7}\fullcirc & \scalebox{0.7}\halfcirc \\
         M4~\cite{wang2024m4} & \scalebox{0.7}\fullcirc & \scalebox{0.7}\fullcirc & \scalebox{0.7}\emptycirc & \scalebox{0.7}\emptycirc & \scalebox{0.7}\emptycirc \\
         RAID~\cite{dugan2024raid} & \scalebox{0.7}\fullcirc & \scalebox{0.7}\fullcirc & \scalebox{0.7}\emptycirc & \scalebox{0.7}\emptycirc & \scalebox{0.7}\emptycirc \\
         MAGE~\cite{li2024mage} & \scalebox{0.7}\fullcirc & \scalebox{0.7}\fullcirc & \scalebox{0.7}\emptycirc & \scalebox{0.7}\emptycirc & \scalebox{0.7}\emptycirc \\
         MixSet~\cite{zhang2024llm} & \scalebox{0.7}\emptycirc & \scalebox{0.7}\fullcirc & \scalebox{0.7}\emptycirc & \scalebox{0.7}\fullcirc & \scalebox{0.7}\emptycirc \\
         ALTA~\cite{molla2024overview} & \scalebox{0.7}\emptycirc & \scalebox{0.7}\fullcirc & \scalebox{0.7}\emptycirc & \scalebox{0.7}\fullcirc & \scalebox{0.7}\halfcirc \\
         HART~\cite{bao2025decoupling} & \scalebox{0.7}\fullcirc & \scalebox{0.7}\fullcirc & \scalebox{0.7}\emptycirc & \scalebox{0.7}\fullcirc & \scalebox{0.7}\emptycirc \\
         FAIDSet~\cite{ta2025faid} & \scalebox{0.7}\fullcirc & \scalebox{0.7}\fullcirc & \scalebox{0.7}\halfcirc & \scalebox{0.7}\fullcirc & \scalebox{0.7}\emptycirc \\
         DetectiAIve~\cite{abassy2024llm} & \scalebox{0.7}\fullcirc & \scalebox{0.7}\fullcirc & \scalebox{0.7}\emptycirc & \scalebox{0.7}\fullcirc & \scalebox{0.7}\emptycirc \\
         \midrule
        {\bf SPEAR} & \scalebox{0.7}\fullcirc & \scalebox{0.7}\fullcirc & \scalebox{0.7}\fullcirc & \scalebox{0.7}\fullcirc & \scalebox{0.7}\fullcirc \\
    \bottomrule
    \end{tabular}
    }
    \caption{Comparison of {\bf SPEAR} with existing AI-text detection datasets. \scalebox{0.7}{\fullcirc}, \scalebox{0.7}{\halfcirc}, and \scalebox{0.7}{\emptycirc} \ indicate the presence, partial presence, or absence of specific instance type in the dataset, respectively.}
    \label{tab:dataset-comparison}
\end{table*}

However, existing datasets under-represent real-world AI-assisted writing scenarios, specifically text that mimics writing styles based on specific-genres and human-AI collaborative text refined at span-level. Absence of such text from datasets leads to poor generalization of AI detectors on real-world scenarios. Moreover, current AI detectors only consider the sentence or document-level detection. AI-generated span identification that allows fine-grained analysis of the AI detectors remains unexplored. To address this important gap, we introduce \textbf{SPEAR}, a dataset containing both human and AI-generated examples, along with examples generated through human-AI collaboration using five LLMs.\footnote{https://github.com/alphaeusdm/SPEAR}

\textbf{SPEAR} represents real-world AI-assisted text generations for three genres (i.e., scientific abstracts, Medium articles, and news articles) to mimic specific writing styles and selective span-level modification of human-written text while avoiding distribution mismatch. Unlike most human-AI collaboration datasets, where AI-generated text is humanized or human text is enhanced using LLMs by paraphrasing, \textbf{SPEAR} includes examples where spans from the human text are replaced with AI-generated text. Our dataset further includes genre-specific persona-enhanced texts, generated by prompting LLMs with specific personas and topics inferred from corresponding human-written texts. 

We validate \textbf{SPEAR} by (1) evaluating the impact of human-AI collaborative text on AI-detectors and assess the generalization of detectors on persona-enhanced text, and (2) investigate the AI-span identification capabilities of language models from human-AI collaborative text. We further address the following three research questions.
\begin{description}[labelwidth=\widthof{{\bf RQ3:}}, leftmargin=!, font=\normalfont]
    \item [{\bf RQ1:}]How does the inclusion of human-AI collaborative text affect the AI-detection models?
    
    \item [{\bf RQ2:}] How does the persona-enhanced variation in the AI-generated text affect the performance of the detection models? Is this performance difference observed across different domains?

    \item [{\bf RQ3:}] Can transformer-based encoder models effectively identify the AI-text spans within the text?
\end{description}

\noindent Our main contributions are as follows:

\begin{itemize}
    \item We introduce {\bf SPEAR}, a dataset of human, AI, and human-AI collaborative English text that reflects real-world AI-assisted writing scenarios with span-level text rephrasing and persona-enhanced generations, and annotated for AI-text detection and AI-text spans identification tasks.


    \item We reveal key limitations of AI text detectors when applied to AI-assisted writing scenarios, demonstrating that using persona-enhanced and human-AI collaborative text improves detection performance, establishing SPEAR as a challenging and necessary resource.


\end{itemize}

\section{Related Work}

Several datasets have been introduced to train AI-detectors~\cite{dugan2024raid,ta2025faid,gritsai2025ai}. Most of these datasets include human- and AI-generated instances annotated with a binary label, either {\em human} or {\em AI}. While some datasets further extend the annotations for authorship attribution task, specifically, including the models that were used to generate the respective text~\cite{dmonte2024classifying, roy2025comprehensive}. A few recent datasets, extend the binary classification to a multiclass classification, by including instances generated with human-AI collaboration~\cite{ta2025faid,abassy2024llm,zhang2024llm}.

Recent studies have shown that many AI-detectors show degraded performance when they encounter paraphrased text~\cite{zhang2024llm}, often used as a detector evasion technique~\cite{pudasaini2025benchmarking}. \citet{hu2023radar} introduced RADAR, an approach that creates adversarial examples during training. Other efforts include datasets like MGTBench~\cite{he2024mgtbench}, CCD~\cite{wang2023evaluating}, DetectRL~\cite{wu2024detectrl}, and RAID~\cite{dugan2024raid}, that use adversarial attacks to modify the AI-generated text. The adversarial attacks include inserting whitespace, paraphrasing, synonym replacement, homoglyph, misspelling, etc. These datasets are aimed to improve the robustness of the detectors.


Most existing detection datasets target sequence classification. The few that provide token-level annotations~\cite{wang2023seqxgpt,zeng2024towards} construct hybrid text by swapping whole sentences of human-written documents with AI-generated ones, so they cannot capture finer edits within a sentence, such as phrase-level rewrites common in AI-assisted writing. Similarly, AI text in most datasets conditions generation on task-specific personas~\cite{ta2025faid}, even though users frequently assign LLMs roles and styles. As a result, no existing dataset combines span-level human-AI edits with persona-conditioned generation.

Unlike previous datasets that only include generations with multiple LLMs and domains, {\bf SPEAR} includes text that reflects real-world AI-assisted writing scenarios, as seen in Table~\ref{tab:dataset-comparison}. Analogous to previous datasets, {\bf SPEAR} includes human-AI collaborative text with span-level modifications and annotations for AI-span identification task.

\section{Dataset Generation}

In this section, we describe the AI-text generation pipeline, the datasets used to compile the human-written texts, the LLMs used to create the datasets, and provide some statistics and human evaluation for the generated dataset quality.

\subsection{Generation Pipeline}
\label{sec:proposed-pipeline}

\begin{figure}[!ht]
    \centering
    \includegraphics[width=\columnwidth]{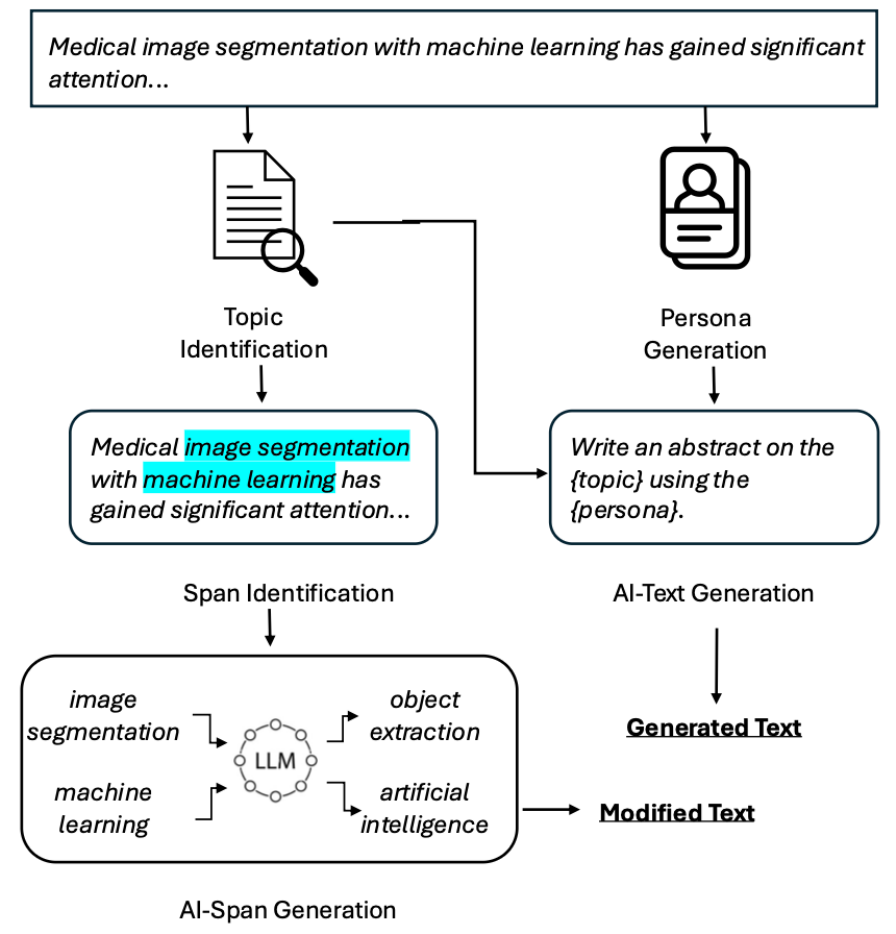}
    \caption{Proposed data generation pipeline.}
    \label{fig:data-pipeline}
\end{figure}

The proposed data generation pipeline is shown in Figure~\ref{fig:data-pipeline}. The automated pipeline mimics naturally occurring AI-assisted writing which involves iterative accept, reject, or edit cycles. It generates AI-text using personas as well as human-AI collaborative text using span replacement. This allows us to control the span boundaries precisely enough to produce reliable ground-truth labels for the span identification task, that is difficult to obtain with extensive manual annotation. The pipeline consists of four modules namely, {\em Topic Identification, Span Identification, AI-Span Generation} module, and {\em AI-Text Generation}. The {\em Topic Generation} module is responsible for identifying the topic of the given input. It takes a domain-specific human-generated text as an input and an LLM is prompted to identify the topic of the input. The identified topic is used during span identification and text generation. The {\em Span Identification and AI-Span Generation} modules are used to generate human-AI collaborative text. In the {\em Span Identification} module, the spans most relevant to the identified topic from the previous step are selected from the input text using an LLM. The span length is not predefined; instead, it may vary from a few tokens (words) to an entire sentence. In the {\em AI-Span Generation} module, an LLM takes the selected spans and the human-written text as inputs and rephrase all the selected spans in the text without changing the context, to output the human-AI collaborative text. We ensure that the generated output is semantically and syntactically accurate.

\begin{table}[!ht]
    \centering
    \resizebox{\columnwidth}{!}{
    \begin{tabular}{clp{5cm}}
    \toprule
         {\bf Domain} & {\bf Attribute} & {\bf Values} \\
         \midrule
         \multirow{3}{*}{Abstracts} & role & Scientist, Engineer, Student, Doctor \\
         \cmidrule{2-3}
         & fluency & native, non-native \\
         \cmidrule{2-3}
         & expertise & expert, proficient, competent, novice \\
         \midrule
         \multirow{3}{*}{Medium} & role & Developer, Designer, Entrepreneur, Educator, Researcher, Doctor \\
         \cmidrule{2-3}
         & fluency & native, non-native \\
         \cmidrule{2-3}
         & expertise & expert, proficient, competent, novice \\
         \midrule
         \multirow{3}{*}{News} & specialization & generalist, investigative, specialist \\
         \cmidrule{2-3}
         & experience & Entry-level, Mid-career, Veteran \\
         \cmidrule{2-3}
         & affiliation & national outlet, local outlet, wire service \\
         \cmidrule{2-3}
         & fluency & native, non-native \\
    \bottomrule
    \end{tabular}
    }
    \caption{Attribute values for each domain.}
    \label{tab:persona-attributes}
\end{table}

In the {AI-Text Generation} module, the identified topic and a domain-specific persona are given as inputs to the model. The LLM is then prompted to generate text related to the given topic and using the persona. In this work, we consider three domains, scientific abstracts representing academic writing, news articles representing journalistic writing, and Medium posts representing informal writing. For the scientific abstracts and Medium articles, three persona attributes are used, {\em role, proficiency}, and {\em fluency}. Whereas for new articles we used {\em specialization, experience, affiliation,} and {\em fluency} attributes. The values for each attribute are shown in Table~\ref{tab:persona-attributes}. We get 32 unique personas for abstracts, 48 personas for Medium, and 54 personas for news articles. These domain-specific personas are generated independently of the identified topic or the human text. The prompts used in the generation pipeline are presented in Table~\ref{tab:generation-prompts}.

\subsection{Source Datasets}
\label{sec:datasets}

We use the following three domain specific datasets for human-written text included in SPEAR.
 
\paragraph{3DLNews}~\cite{ariyarathne20243dlnews} is a large dataset of news articles extracted from sources like newspapers, TV, and radio stations. The articles span between 1996 and 2024. The dataset was collected by scrapping Google and twitter and further filtering was employed to remove non-news articles and posts. To create our dataset, we sampled 15,000 news articles from this dataset spanning between 2010 and 2020.

\paragraph{peS2o}~\cite{peS2o} is a dataset of about 40 million open-access academic papers derived from the S2ORC~\cite{lo2020s2orc} and S2AG~\cite{wade2022semantic} datasets. For our dataset, we use the S2AG data split, where each instance in the dataset contains a paper title, abstract, citations, and other metadata. We randomly sample about 15,000 instances from 2010 to 2020 and use the abstract of each instance for our dataset.

\paragraph{Medium articles} is a collection of about 190,000 articles extracted from Medium, an online publishing platform for written that includes articles and blog-style texts.\footnote{\url{https://www.kaggle.com/datasets/fabiochiusano/Medium-articles}} The dataset includes articles from 2016 to 2021. Similar to the other two domains, we sample 15,000 articles from this dataset that were authored before 2021.

We use 5,000 examples from each domain to create SPEAR's human-written text sub-set. To generate text with LLMs we use another 5,000 human-written examples that were used to identify the topics as described in Section~\ref{sec:proposed-pipeline}. An additional 5,000 instances were used for the human-AI collaborative text.

\subsection{Models}

To generate the data, we used five models; {\bf gpt-oss-120b} \cite{agarwal2025gpt}, {\bf Qwen3-32B} \cite{yang2025qwen3}, {\bf Llama-3.3-70B-Instruct} \cite{grattafiori2024llama}, {\bf Mistral-Small-3.2-24B-Instruct}, and {\bf Falcon-H1-34B-Instruct} \cite{falconh1}. We chose these models as they are open-source and require limited resources. The models are run on two A100 80GB GPUs.

\subsection{Dataset Statistics}
\label{sec:data-stats}

\noindent Table~\ref{tab:data-stats} shows the number of human, AI, human-AI collaborative text instances for each of the three domains. Across the three domains, we sampled 15,000 human-generated examples from the domain-specific datasets. For each domain, we sampled 5,000 human-written examples for which we identify the topic and use the identified topic and different personas to obtain LLM-generated examples. We generated close to 2.6 million text instances using the different personas and five LLMs. We observed that some LLMs like Mistral and GPT-OSS generated empty strings for some personas. These were removed from the dataset during the pre-processing step. Additionally, we also remove examples with less than 50 tokens. For the human-AI collaborative texts, we apply the same pre-processing steps. We use an additional 5,000 examples for each domain to generate human-LLM collaborative text. After pre-processing, we obtain around 44,410 human-AI collaborative instances across all domains and using five different LLMs. An additional 5,000 examples per domain were used as a human-written sample of the dataset.

\begin{table}[!ht]
    \centering
    \resizebox{\columnwidth}{!}{
    \begin{tabular}{lccccc}
    \toprule
        {\bf Domain} & \makecell{{\bf \# persona} \\ {\bf attributes}} & {\bf \# personas} &{\bf Human} & {\bf AI} & {\bf Human-AI} \\
        \midrule
        Abstracts & 3 & 32 & 5,000 & 795,085 & 17,340 \\
        Medium & 3 & 48 & 5,000 & 847,847 & 14,840 \\
        News & 4 & 54 & 5,000 & 972,892 & 12,230 \\
        \midrule
        Total & 10 & 134 & 15,000 & 2,615,824 & 44,410 \\
    \bottomrule
    \end{tabular}
    }
    \caption{Dataset statistics for all the domains.}
    \label{tab:data-stats}
\end{table}

For the two tasks of AI-text detection and AI-text spans identification, we sampled the generated instances such that the two task-specific datasets include similar number of examples generated by each LLM and domain. For the AI-text detection task, examples from the human, AI, and human-AI collaborative text were used, while for AI-text spans detection we primarily used human-AI collaborative text with a few additional human and AI-generated examples. The number of examples in the train, dev, and test splits for the two tasks are shown in Table~\ref{tab:task-data-stats}. Since we do not reuse the human-written examples LLM or human-LLM text generation, there is no source leakage across train, dev, and test splits.

\begin{table}[!h]
    \centering
    \resizebox{\columnwidth}{!}{
    \begin{tabular}{l|ccc|c}
    \toprule
         {\bf Task} & {\bf Train} & {\bf Dev} & {\bf Test} & {\bf Total} \\
         \midrule
         AI-Text Detection & 32,186 & 1,694 & 1,784 & 35,664 \\
         AI-Text Span Identification & 10,432 & 550 & 578 & 11,560 \\
    \bottomrule
    \end{tabular}
    }
    \caption{Sample Dataset Statistics used for the AI-text detection and AI-text spans identification tasks.}
    \label{tab:task-data-stats}
\end{table}

\subsection{Human Evaluation}

To evaluate the quality of AI-generated  text and establish a human baseline for the AI-text detection task, we conduct a human evaluation with two annotators. The annotators were graduate students in computer science highly proficient in English. In line with well-established practices in the field \cite{akhbardeh2021findings}, each annotator rated 150 examples for fluency, quality, coherence, and specificity using a 5-point Likert scale, and further labeled each example as human-written, AI-generated, or human-AI collaborative. The annotation sample is representative of different models and domains. As seen in Table~\ref{tab:human-classification}, annotators achieved only 0.36 accuracy and 0.32 F1-score classifying the AI-text, with AI-text detection having the lowest accuracy followed by human-AI collaborative and human-written text respectively. The quality of the AI-generated text was broadly comparable across models and matched or exceeded human-written text as seen in Figure~\ref{fig:eval-scores}, with gpt-oss having the best overall quality. The performance of human evaluators classifying the text is consistent with the quality ratings, suggesting that AI-generated and human-AI collaborative is of high quality, and often indistinguishable from human-written text. Additional results are presented in Appendix~\ref{sec:human-evaluation-add-results}.

\begin{table}[!h]
    \centering
    \resizebox{\columnwidth}{!}{
    \begin{tabular}{c|cccc}
    \toprule
         {\bf Annotator} & {\bf Accuracy} & {\bf Precision} & {\bf Recall} & {\bf F1}  \\
         \midrule
         Annotator 1 & 0.307 & 0.308 & 0.304 & 0.303 \\
         Annotator 2 & 0.413 & 0.396 & 0.379 & 0.339 \\
         \midrule
         Overall & 0.360 & 0.352 & 0.340 & 0.321 \\
    \bottomrule
    \end{tabular}
    }
    \caption{AI-text classification from human evaluation.}
    \label{tab:human-classification}
\end{table}

\section{Experimental Design}

In this section we describe the experimental setup used to benchmark the dataset. For the task of AI-text detection, we train and evaluate Logistic Regression (LR) with TF-IDF and GLoVe vectors as inputs, and further fine-tune three encoder models, RoBERTa, DeBERTa, and DistilBERT. For the task for AI-text spans identification, we fine-tuned RoBERTa, DeBERTa, and DistilBERT.

\paragraph{AI-Text Detection} 

We trained the models described above to distinguish between the following three labels: {\em human}, {\em LLM}, and {\em human-AI}. For this experiment, we use a sample of human-generated, AI-generated and human-AI collaborative text. The models are fine-tuned for the multi-class classification task using the train split. We also fine-tune the models for human vs human-AI text detection. The language models were fine-tuned with a learning rate of 1e-5 for 10 epochs using a batch size of 16, whereas for LR we select the best regularization strength among 0.1, 1, and 10 using grid search. We also evaluate two training-free zero-shot detectors to compare against the encoder-based detectors. We report accuracy, precision, recall, and macro-F1 scores for each model.

\begin{table*}[!ht]
    \centering
    \resizebox{0.82\textwidth}{!}{
    \begin{tabular}{c|c|cccc|cccc}
    \toprule
        \multirow{3}{*}{{\bf Domain}} & \multirow{3}{*}{{\bf Model}} & \multicolumn{8}{c}{{\bf Labels Split}} \\
        \cmidrule{3-10}
        & & \multicolumn{4}{c|}{H-HLLM} & \multicolumn{4}{c}{All} \\
        \cmidrule{3-10}
        & & Accuracy & Precision & Recall & F1 & Accuracy & Precision & Recall & F1 \\
        \midrule
        \multirow{5}{*}{Abstracts} & LR+TF-IDF & 0.633 & 0.616 & 0.605 & 0.605 & 0.761 & 0.738 & 0.729 & 0.729 \\
        & LR+GLoVe & 0.593 & 0.567 & 0.555 & 0.549 & 0.719 & 0.682 & 0.675 & 0.664 \\
        & RoBERTa & 0.729 & 0.721 & 0.713 & 0.716 & 0.836 & 0.821 & 0.817 & 0.818 \\
        & DeBERTa & 0.769 & 0.765 & 0.753 & 0.757 & 0.871 & 0.862 & 0.853 & 0.856 \\
        & DistilBERT & 0.704 & 0.694 & 0.687 & 0.689 & 0.807 & 0.789 & 0.788 & 0.789 \\
        & Fast-DetectGPT & 0.426 & 0.277 & 0.266 & 0.270 & 0.619 & 0.583 & 0.585 & 0.584 \\
        & Binoculars & 0.409 & 0.277 & 0.268 & 0.271 & 0.601 & 0.583 & 0.577 & 0.578 \\
        \midrule
        \multirow{5}{*}{Medium} & LR+TF-IDF & 0.682 & 0.661 & 0.626 & 0.628 & 0.740 & 0.764 & 0.745 & 0.746\\
        & LR+GLoVe & 0.640 & 0.604 & 0.587 & 0.586 & 0.702 & 0.720 & 0.696 & 0.698 \\
        & RoBERTa & 0.767 & 0.755 & 0.738 & 0.744 & 0.838 & 0.861 & 0.845 & 0.850 \\
        & DeBERTa & 0.825 & 0.818 & 0.804 & 0.810 & 0.858 & 0.878 & 0.864 & 0.870 \\
        & DistilBERT & 0.777 & 0.767 & 0.749 & 0.755 & 0.798 & 0.818 & 0.815 & 0.816 \\
        & Fast-DetectGPT & 0.385 & 0.278 & 0.241 & 0.258 & 0.504 & 0.550 & 0.553 & 0.549 \\
        & Binoculars & 0.463 & 0.306 & 0.294 & 0.299 & 0.522 & 0.530 & 0.555 & 0.540 \\
        \midrule
        \multirow{5}{*}{News} & LR+TF-IDF & 0.752 & 0.736 & 0.662 & 0.675 & 0.839 & 0.817 & 0.761 & 0.767 \\
        & LR+GLoVe & 0.685 & 0.625 & 0.587 & 0.588 & 0.795 & 0.721 & 0.700 & 0.692 \\
        & RoBERTa & 0.933 & 0.941 & 0.905 & 0.920 & 0.951 & 0.946 & 0.930 & 0.937 \\
        & DeBERTa & 0.927 & 0.930 & 0.903 & 0.915 & 0.959 & 0.959 & 0.938 & 0.947 \\
        & DistilBERT & 0.938 & 0.951 & 0.909 & 0.926 & 0.949 & 0.944 & 0.927 & 0.935 \\
        & Fast-DetectGPT & 0.450 & 0.316 & 0.280 & 0.295 & 0.668 & 0.608 & 0.611 & 0.608 \\
        & Binoculars & 0.464 & 0.280 & 0.269 & 0.274 & 0.606 & 0.569 & 0.541 & 0.552 \\
        \midrule
        \multirow{5}{*}{All} & LR+TF-IDF & 0.675 & 0.667 & 0.593 & 0.580 & 0.775 & 0.768 & 0.727 & 0.723\\
        & LR+GLoVe & 0.646 & 0.613 & 0.561 & 0.542 & 0.726 & 0.712 & 0.668 & 0.644 \\
        & RoBERTa & 0.802 & 0.793 & 0.776 & 0.782 & 0.865 & 0.858 & 0.850 & 0.853 \\
        & DeBERTa & 0.807 & 0.794 & 0.793 & 0.793 & 0.896 & 0.896 & 0.879 & 0.885 \\
        & DistilBERT & 0.798 & 0.790 & 0.768 & 0.776 & 0.852 & 0.845 & 0.836 & 0.839 \\
        & Fast-DetectGPT & 0.482 & 0.292 & 0.288 & 0.289 & 0.618 & 0.580 & 0.592 & 0.585 \\
        & Binoculars & 0.503 & 0.297 & 0.296 & 0.294 & 0.617 & 0.571 & 0.576 & 0.572 \\
    \bottomrule
    \end{tabular}
    }
    \caption{Accuracy, Precision, Recall, and F1-scores of the AI-text detection models.}
    \label{tab:classification-results}
\end{table*}

\paragraph{AI-Text Spans Identification}

We look at the task of AI-text span identification, where we identify the AI-generated text spans from the given input text. The language models described above are fine-tuned with a token classification head. The examples used to fine-tune were transformed into the BIO format, with {\em O} representing the human-generated tokens, while {\em B-LLM} and {\em I-LLM} represent the AI-text tokens. We use the same hyperparameters that were used to fine-tune the AI-text detection models. Two metrics are computed, token-F1 (TF1) that considers partial match and span-F1 (SF1) that considers only exact span match, to evaluate the models. Previous works have shown that decoder-only LLMs underperform encoder-only models on span identification task~\cite{dmonte2025exploring, dmonte2026sunder}, hence we only use encoder-only models for this evaluation.

\section{Results}

Table~\ref{tab:classification-results} shows the performance of of the models on the sequence classification task. We first trained domain specific and combined models for human vs human-AI (H-HLLM) classification task. DeBERTa performs best among all models on two of the three domains. On scientific abstracts, DeBERTa achieves an accuracy of 0.769 and F1-score of 0.757. For Medium domain the model achieves an accuracy of 0.825 and F1-score of 0.810. Unlike these two domains, for the news domain, we observe that DistilBERT achieves the best performance with accuracy and an overall F1-score of 0.938 and 0.926 respectively. DeBERTa fine-tuned on combined dataset of all three domains had an accuracy of 0.807 and F1-score of 0.793.

In addition to the binary classification task, we fine-tune the models for multi-class classification, specifically, to distinguish between the human, LLM, and human-AI text. Similar to the binary classification experiments, we fine-tune domain specific models and models on the combined dataset of the three domains. As seen in Table~\ref{tab:classification-results}, DeBERTa outperforms all other models across all three domains and on the combined domain dataset. The performance varies across different domains with minimal gains observed for News domain. The lower performance of the models for some domains can be attributed to its performance identifying different label types. For all domains, the models are able to identify AI-generated text accurately, however, they struggle with identifying human and human-AI collaborative text, affecting their overall performance. Comparing the encoder models with zero-shot detectors, we observe that zero-shot detectors underperform the best encoder-based detector. These zero-shot detectors are designed for binary classification, and their low performance can be attributed to this limitation of these detectors. These results further demonstrate that SPEAR is a challenging dataset across detectors.

\begin{table*}[!h]
    \centering
    \resizebox{0.82\textwidth}{!}{
    \begin{tabular}{c|cccc|cccc}
    \toprule
        \multirow{3}{*}{{\bf Model}} & \multicolumn{8}{c}{{\bf Labels Split}} \\
        \cmidrule{2-9}
        & \multicolumn{4}{c|}{H-HLLM} & \multicolumn{4}{c}{All} \\
        \cmidrule{2-9}
        & Accuracy & Precision & Recall & F1 & Accuracy & Precision & Recall & F1 \\
        \midrule
        Llama-70B & 0.885 & 0.713 & 0.774 & 0.737 & 0.880 & 0.794 & 0.778 & 0.782 \\
        Falcon-34B & 0.883 & 0.716 & 0.811 & 0.749 & 0.878 & 0.791 & 0.865 & 0.814 \\
        Qwen-32B & 0.895 & 0.733 & 0.808 & 0.762 & 0.909 & 0.823 & 0.866 & 0.840 \\
        Mistral-24B & 0.892 & 0.719 & 0.751 & 0.734 & 0.905 & 0.815 & 0.851 & 0.830 \\
        GPT-OSS-120B & 0.881 & 0.707 & 0.780 & 0.734 & 0.895 & 0.805 & 0.827 & 0.809 \\
    \bottomrule
    \end{tabular}
    }
    \caption{Results for the leave-one-generator-out ablation.}
    \label{tab:leave-one-out}
\end{table*}

To further evaluate the generalization of the dataset, we leave-one-generator-out during training. We train the DeBERTa model with text generated with all but one generator. The results in Table~\ref{tab:leave-one-out} show comparable performance in both H-HLLM and All settings, demonstrating generalization of SPEAR. We fine-tune token classification models to identify AI-generated spans from the human-AI collaborative text. Similar to the classification task, we fine-tune domain specific and combined models. The F1-scores for fine-tuned models are shown in Table~\ref{tab:token-results}. 

\begin{table}[!ht]
    \centering
    \resizebox{\columnwidth}{!}{
    \begin{tabular}{c|cc|cc|cc}
    \toprule
        \multirow{3}{*}{\bf Domain} & \multicolumn{6}{c}{\bf Model} \\
        \cmidrule{2-7}
        & \multicolumn{2}{c|}{RoBERTa} & \multicolumn{2}{c|}{DeBERTa} & \multicolumn{2}{c}{DistilBERT} \\
        \cmidrule{2-7}
        & TF1 & SF1 & TF1 & SF1 & TF1 & SF1 \\
        \midrule
        Abstracts & 0.575 & 0.225 & 0.610 & 0.261 & 0.556 & 0.158 \\
        Medium & 0.402 & 0.000 & 0.604 & 0.256 & 0.524 & 0.133 \\
        News & 0.690 & 0.180 & 0.723 & 0.246 & 0.705 & 0.135 \\
        \midrule
        All & 0.630 & 0.223 & 0.654 & 0.272 & 0.592 & 0.158 \\
    \bottomrule
    \end{tabular}
    }
    \caption{F1-score for the sequence labeling models.}
    \label{tab:token-results}
\end{table}

\noindent Similar to the classification task, DeBERTa outperforms other two models across all domains. On the Medium domain, we see that the model achieves a TF1 score of 0.604 indicating that the model can identify partial spans, however, it struggles to identify full spans. For abstracts and news domains, we see that the models at times identify full AI-generated spans, but the performance is lower. On the model trained with a combined domain dataset, we obtain a TF1 score of 0.654 and a SF1 score of 0.272, indicating that the model is unable to identify the exact spans with higher precision. Overall, the results of the token classification models indicate that while the language models are able to identify if the text is human or AI-generated, they struggle with identifying the exact text spans that are generated by LLM from the human-AI collaborative text. The low exact-match SF1 is driven largely by boundary imprecision rather than a complete failure to localize. The detectors are able to identify the correct region of AI-generated span, but are less precise where the exact span begins and ends.

\section{Discussion}

In this section, we revisit the three research questions mentioned in Section~\ref{sec:introduction}.

\begin{resultbox}
{\bf RQ1:} How does the inclusion of human-AI collaborative text affect the AI-detection models?
\end{resultbox}

\begin{figure*}[!h]
    \centering
    \begin{subfigure}[b]{0.32\textwidth}
        \centering
        \includegraphics[width=\textwidth]{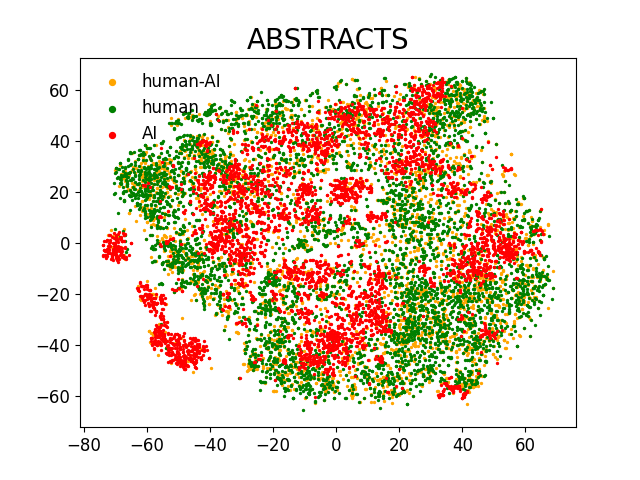}
        \caption{}
    \end{subfigure}
    \begin{subfigure}[b]{0.32\textwidth}
        \centering
        \includegraphics[width=\textwidth]{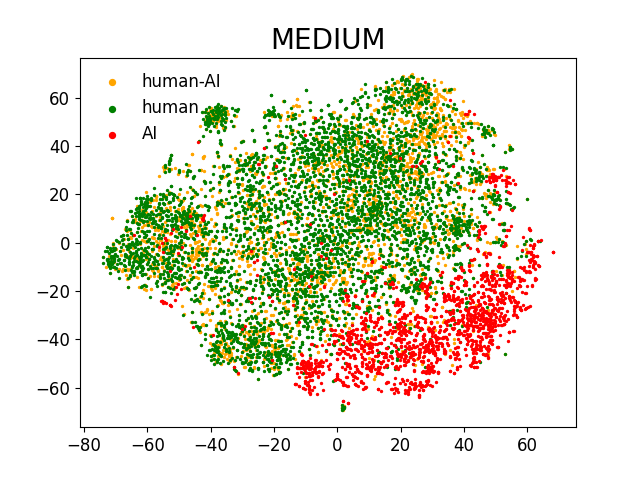}
        \caption{}
    \end{subfigure}
    \begin{subfigure}[b]{0.32\textwidth}
        \centering
        \includegraphics[width=\textwidth]{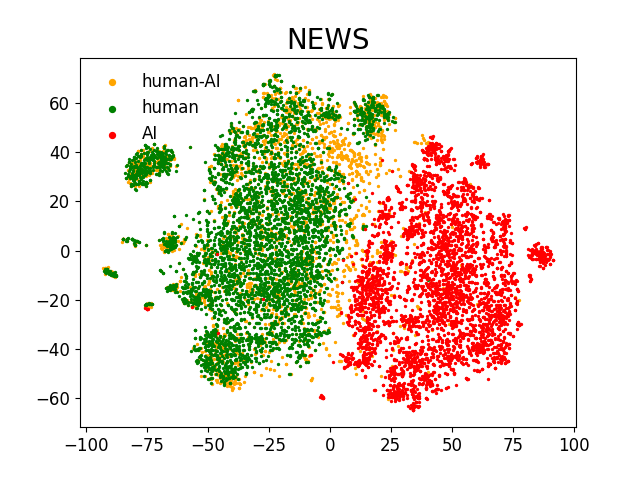}
        \caption{}
    \end{subfigure}

    \caption{Per-label clusters on the training dataset for each domain. The embedding for each training example is obtained using the RoBERTa model and these are then transformed into a 2-D vectors with t-SNE.}
    \label{fig:cluster-analysis}
\end{figure*}

\noindent In Table~\ref{tab:classification-results} we see that the performance of the domain specific and combined domain models is lower when we include the human-AI collaborative text along with the human-generated text. This observation is consistent across binary and multi-class classification. We therefore visualize the embeddings of the examples from the training dataset to understand the similarities and differences between the human, human-AI, and LAI-generated texts. We use the pre-trained RoBERTa model to get the sentence representations for each text examples. Similar to the prior work by~\cite{devlin2019bert}, we concatenate the last four hidden layers of the RoBERTa model to obtain the text representation. These high-dimensional embeddings are then converted into two-dimensional vectors using t-SNE.

Figure~\ref{fig:cluster-analysis} shows the clusters for the three domains. As seen, for the abstracts domain, we see that there is a significant overlap between the human-generated and human-AI collaborative text, with some overlap with the AI-generated text as well. However, most AI-generated texts form small clusters and can be separated from the other two labels. For the Medium domain, the human and human-AI text have a significant overlap, while AI-generated texts can be clustered with minimal overlap with the other two labels. The news domain also have substantial overlap between the human-generated and human-AI collaborative text with some non-overlapping human-AI texts. However, unlike the other two domains, the AI-generated text is clearly separable from the other two text types. These clusters can be used to justify the performance of the sequence classification models. The human-AI collaborative text is generated by replacing certain spans in the human-written text with LLM generated spans. Hence, the human and human-AI text share several linguistic similarities leading to substantial overlap between their embeddings. This overlap indicates high similarity that may render the fine-tuned model to inefficiently distinguish between the two classes. It is thus imperative to train AI detection models with such human-AI collaborative text and design techniques to efficiently distinguish between human and human-AI text.

\begin{resultbox}
{\bf RQ2:} How does the persona-enhanced variation in the AI-generated text affect the performance of the detection models? Is this performance difference observed across different domains?
\end{resultbox}

\begin{figure*}[!ht]
    \centering
    \includegraphics[width=\textwidth]{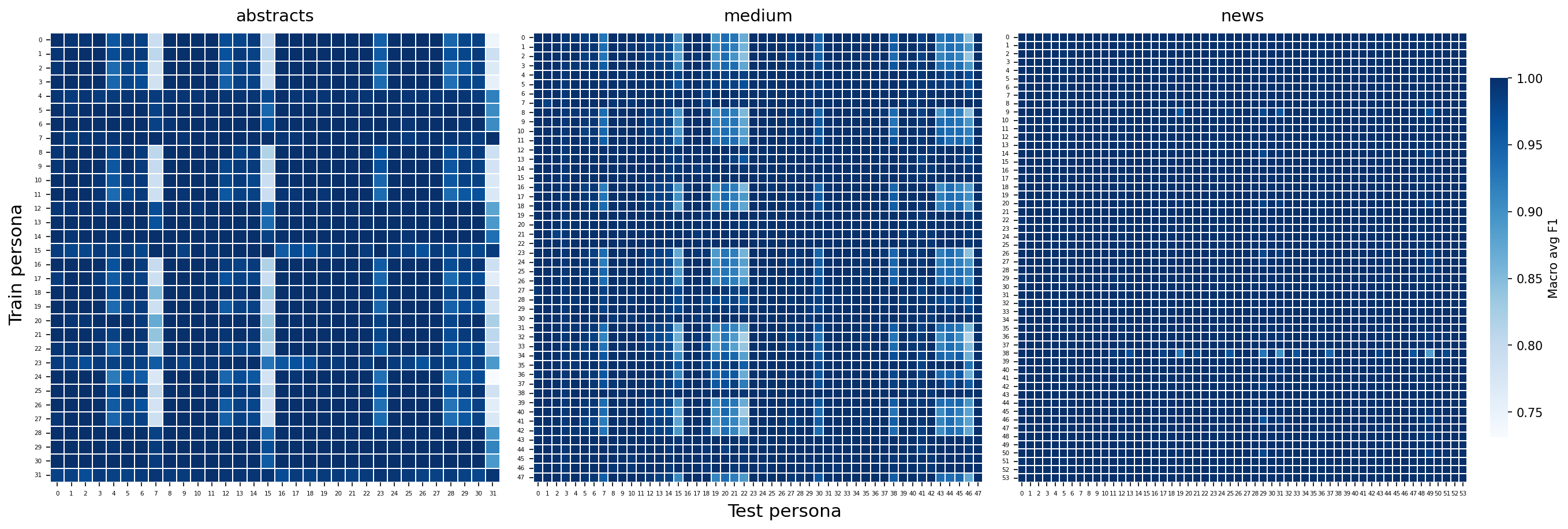}
    
    \caption{F1-scores for the models trained with a single persona and tested with every other persona for each domain. different number of personas due to varying number of attributes and their corresponding values for each genre. The comparison shows how different personas affect different genres.}
    \label{fig:persona-scores}
\end{figure*}

\noindent Most previous works of AI-text detection evaluate the generalizability of the detection models considering different dimensions like LLMs used to generate the text, prompting and sampling strategies, etc. However, there lacks an evaluation of the generalizability of the AI-detection models considering the personas used to generate text with LLMs. We evaluate how the models trained with text generated using a specific persona perform when used to detect text generated with some other persona. We fine-tune models using domain specific datasets described in Section~\ref{sec:data-stats}. Specifically, each model is fine-tuned with texts generated with one persona and evaluated with texts generated with all other personas.

Figure~\ref{fig:persona-scores} reports model performance by domain. For the abstracts domain, we see that for most personas, there is no impact on the model performance. While we see a significant drop in F1-scores for some personas. For Medium domain, we see that the performance of the models trained with specific personas is lower when evaluated on text generated with different personas. Unlike these two domains, for the news domain we observe that the models trained on different personas do not degrade in performance when evaluated on text generated with other personas. As we show in Appendix~\ref{sec:similarity-analysis}, for the abstracts and Medium domain, although there are lexical variations in the text generated with different personas, for most LLMs, they have a high semantic similarity. Whereas for the news domain, semantic similarity is comparatively low. The high performance of the models trained with specific persona and evaluated with other persona can be attributed to the high semantic similarity between the text in the abstracts and Medium domains. Furthermore, including texts generated with different personas in the training dataset have varying effect on the different domain models. The results also suggest that for domains where different personas influence the AI-text detection models, the text semantics are more prevalent than lexical and syntactic structure of the text.

\begin{resultbox}
{\bf RQ3:} Can transformer-based encoder models effectively identify the AI-text spans within the text?    
\end{resultbox}

\noindent We show that models struggle to identify AI-text spans from the human-AI collaborative text, with the models inability to identify spans more pronounced in some domains than the others (see Table~\ref{tab:token-results}). This low performance of the models can be attributed to the similarity between the human-written and AI-generated spans. As seen in Figure~\ref{fig:cluster-analysis}, there is a substantial overlap between the human and human-AI collaborative text. The overlap indicates that the two types of text have similar linguistic characteristics and patterns that can in turn lead to the model incorrectly labeling AI-text spans as human-written.

\section{Conclusion}

In this paper, we introduce \textbf{SPEAR}, a first-of-its-kind span-focused persona-enhanced human-AI collaborative text recognition dataset. SPEAR aims to capture variation in AI text detection by representing three genres and five LLMs. Unlike existing datasets, SPEAR replicates real-world AI-assisted text and also introduces the task of AI-text span identification for robust AI-text detection. Using the dataset, we analyzed the impact of persona-enhanced generations and human-AI collaborative text on the detectors performance. The answers to the three research questions (RQs) explored are as follows:


\begin{resultbox}
    For {\bf RQ1}, we find that training detectors with human-AI collaborative text degrades their performance in distinguishing between human and human-AI collaborative text.
\end{resultbox}
\vspace{0.5mm}
\begin{resultbox}
    For {\bf RQ2}, our experiments show that some personas may degrade the overall precision of the AI-text detectors and the effect is pronounced for some genres and persona than the others.
\end{resultbox}
\vspace{0.5mm}
\begin{resultbox}
    For {\bf RQ3}, the experiments suggest that encoder-models are inefficient in identifying AI-generated spans from human-AI collaborative text.
\end{resultbox}

\noindent In future work, we plan to extend this dataset to include generations from proprietary models and across other domains. Moreover, we plan to develop approaches to improve robustness of detectors across personas and further design techniques and experiment with other models to improve their accuracy in identifying AI-generated spans. Additionally, we plan to explore the dataset generation pipeline for data augmentation across several natural language tasks. Finally, as SPEAR is currently an English-only dataset, we plan to augment this dataset with more languages, such as Portuguese and Spanish, opening avenues for multilingual processing using SPEAR. 

\section*{Limitations}

The dataset introduced in this work include generations only from open-source models. Furthermore, the dataset spans only three genres and the personas are constructed with limited attributes. The findings may vary for genres that are not explored in this work. As the main contribution of this paper is the dataset and not methodological innovation, we limit the experiments to three encoder-only models with the primary purpose of validating the dataset. Other models may exhibit different behavior for the two tasks studied in this work and may provide additional insights into AI-text detectors.


\section*{Acknowledgments}

We would like to thank the human annotators who contributed to the creation of SPEAR. We further thank the ARR anonymous reviewers for their insightful feedback. 

\bibliography{custom}

\clearpage

\appendix


\section{Human Evaluation Additional Results}
\label{sec:human-evaluation-add-results}

\begin{figure}[!ht]
    \centering
    \includegraphics[width=\linewidth]{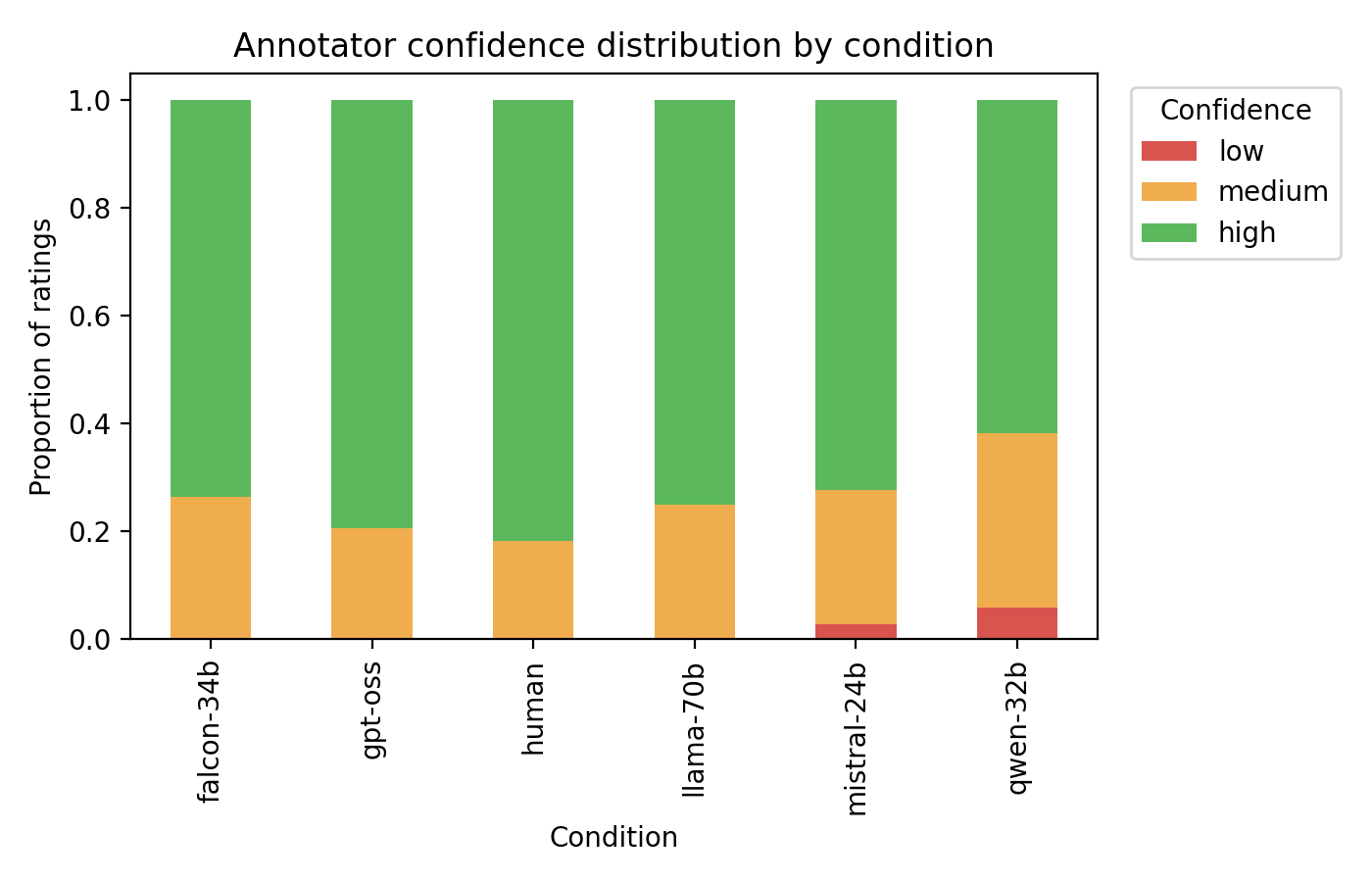}
    \caption{Annotator confidence across different text generation models.}
    \label{fig:ann-conf}
\end{figure}

\begin{figure}[!ht]
    \centering
    \includegraphics[width=\linewidth]{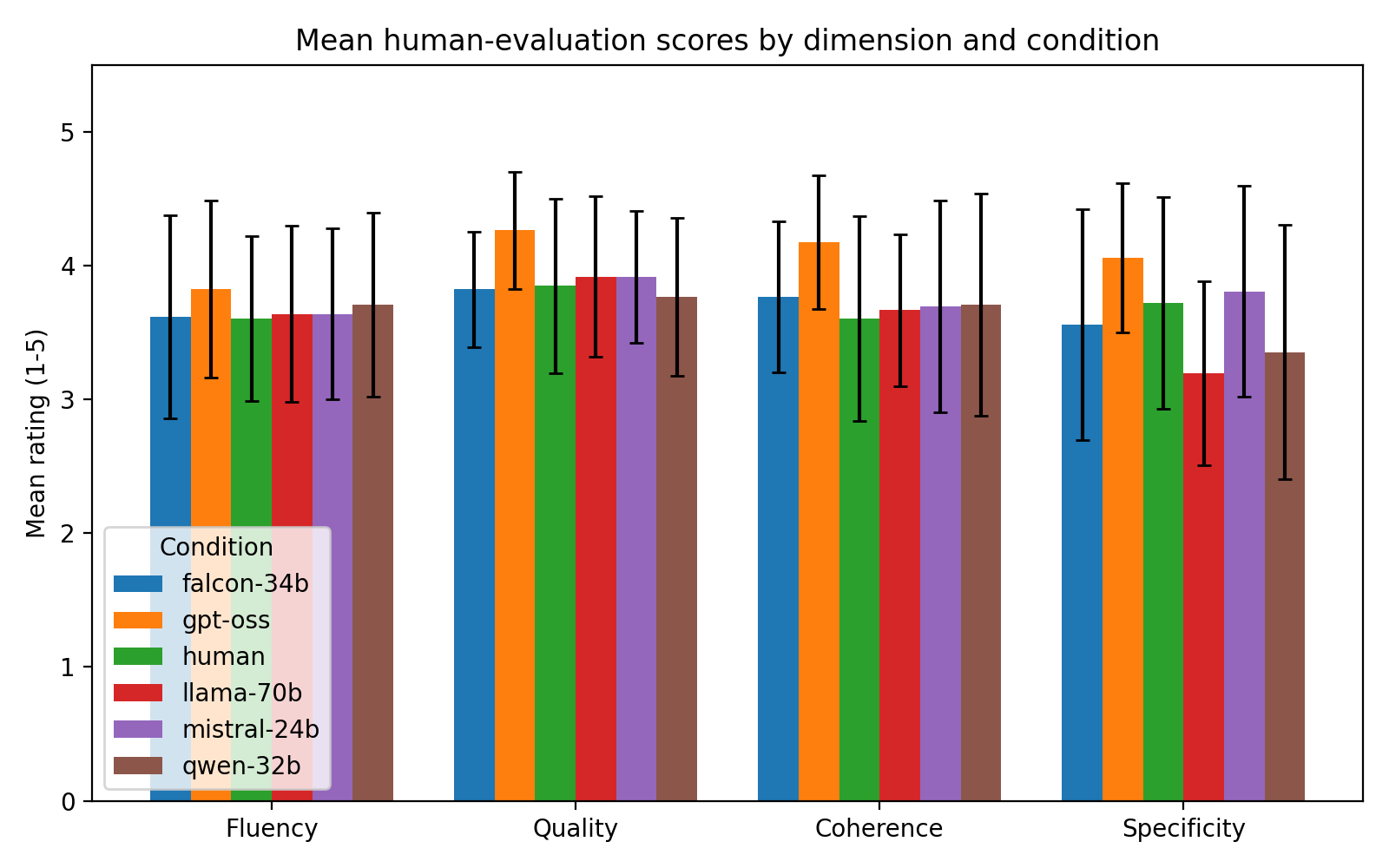}
    \caption{Evaluation scores per condition used to check the generated text quality.}
    \label{fig:eval-scores}
\end{figure}

In this section, we provide some additional results from the human evaluations. As seen in Figure~\ref{fig:ann-conf}, we see that both annotators annotate most examples with high confidence, with a few examples generated with Mistral and Qwen models annotated with a low confidence. This may indicate minor inconsistencies in the text generated using these models. Looking at the quality scores per condition in Figure~\ref{fig:eval-scores}, we see that AI-generated text is more fluent than human-written text, with it also being more coherent than human text. In terms of specificity, most models are comparable or slightly less specific than human text, while the overall quality of AI-generated text across all models is comparable or slightly better than the human-written text. These observations suggest that LLMs generated high quality text and is comparable or slightly better than human-written text across multiple dimensions.

\begin{figure}[!ht]
    \centering
    \includegraphics[width=\linewidth]{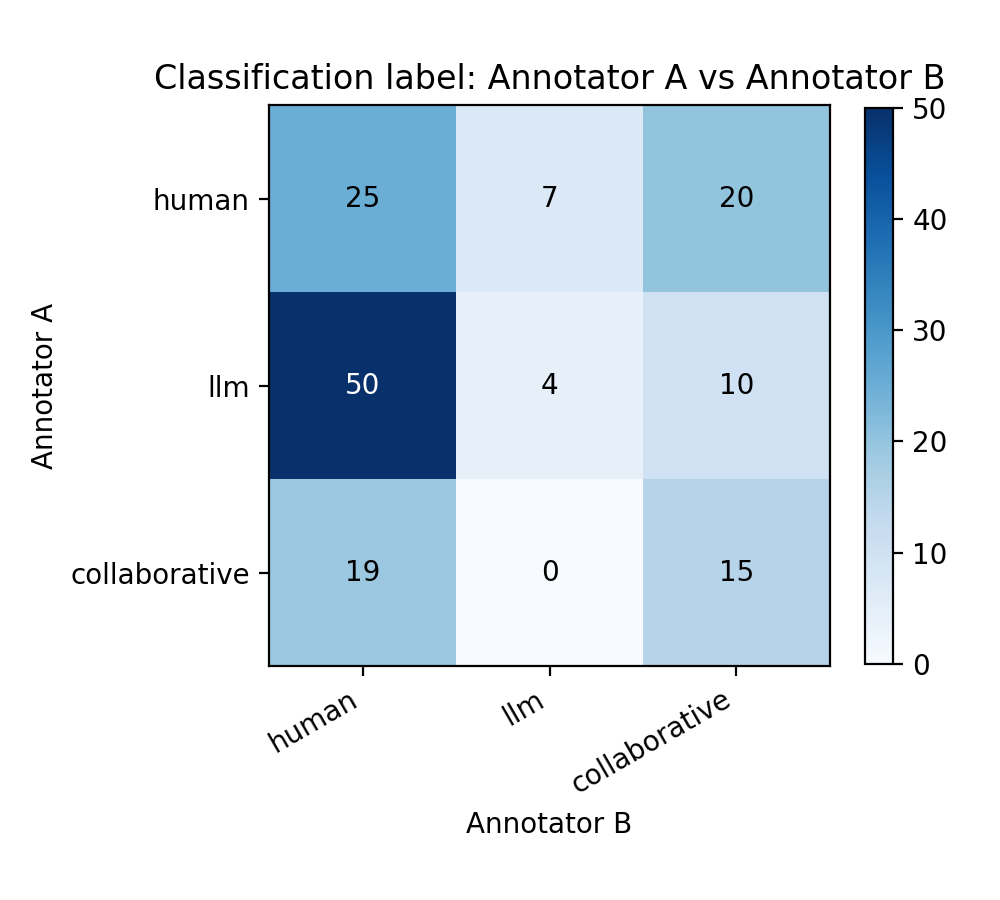}
    \caption{Confusion Matrix for AI-text detection across two annotators.}
    \label{fig:con-matrix}
\end{figure}

We also compare the annotators across agreement classifying the human, LLM, and human-AI collaborative text. Through Figure~\ref{fig:con-matrix}, we see that both annotators disagree between LLM and human written text, with them have about 50\% agreement distinguishing between human-AI collaborative text. This suggest that human, LLM, and human-AI collaborative text is highly indistinguishable by humans.

\begin{table*}[!t]
    \centering
    \resizebox{0.8\linewidth}{!}{
    \begin{tabular}{p{4.5cm}|p{10.5cm}}
    \toprule
        {\bf Task} & {\bf Prompt} \\
        \midrule
        Topic Identification & You are an expert in topic identification. Your task is to investigate the input and identify the main topic of the text.
        Output the topic in a JSON format as follows: {"topic": "<identified-topic>"}. \\
        \midrule
        Span Identification & You are an expert in {topic}. Your task is to identify the token spans related to {topic}, from the given text. Output the identified spans as a list of python strings in the following format: `Spans: <list of identified spans>`. \\
        \midrule
        Span Generation & You are a helpful AI assistant. Your task is to rephrase the specified span from the given text. Keep the other text unchanged and output the updated text. Output the complete text with rephrased span in a JSON format as follows: {"Updated text": "", "Rephrased Span": ""}. \\
        \midrule
        Text Generation (Abstracts) & You are a \{role\} who is a \{fluency\} English speaker and \{expertise\} in the given topic. Generate a scientific paper abstract on the given topic.
        Output only the main abstract text in a JSON format as follows: {"Generated text": ""}. \\
        \midrule
        Text Generation (News) & You are a \{specialization\} \{experience\} news reporter working at a \{affiliation\} and are a \{fluency\} English speaker. Generate a news article on the given topic in fewer than 1000 words.
        Output only the main article text in a JSON format as follows: {"Generated text": ""}. \\
        \midrule
        Text Generation (Medium) & You are a \{role\} who is a \{fluency\} English speaker and \{expertise\} in the given topic. Generate an article on the given topic in fewer than 1000 words.
        Output only the main article text in a JSON format as follows: {"Generated text": ""}. \\
        \bottomrule
    \end{tabular}
    }
    \caption{The prompts used in the generation pipeline. Text generation prompts vary for each domain and these are presented for each domain.}
    \label{tab:generation-prompts}
\end{table*}

\section{Similarity Analysis}
\label{sec:similarity-analysis}

\begin{figure*}[!ht]
    \centering
    \begin{subfigure}[b]{0.32\textwidth}
        \centering
        \includegraphics[width=\textwidth]{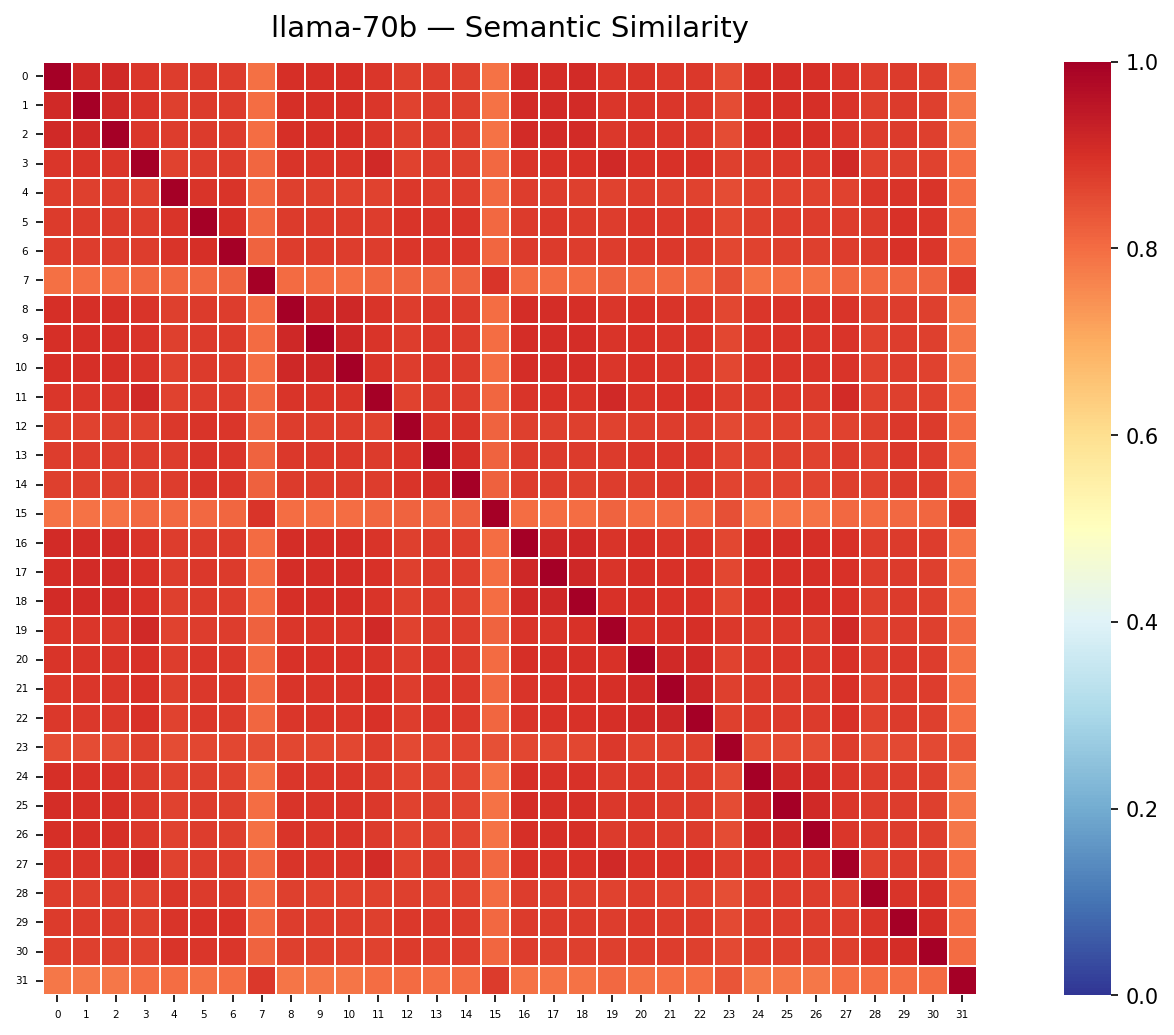}
        \caption{}
    \end{subfigure}
    \begin{subfigure}[b]{0.32\textwidth}
        \centering
        \includegraphics[width=\textwidth]{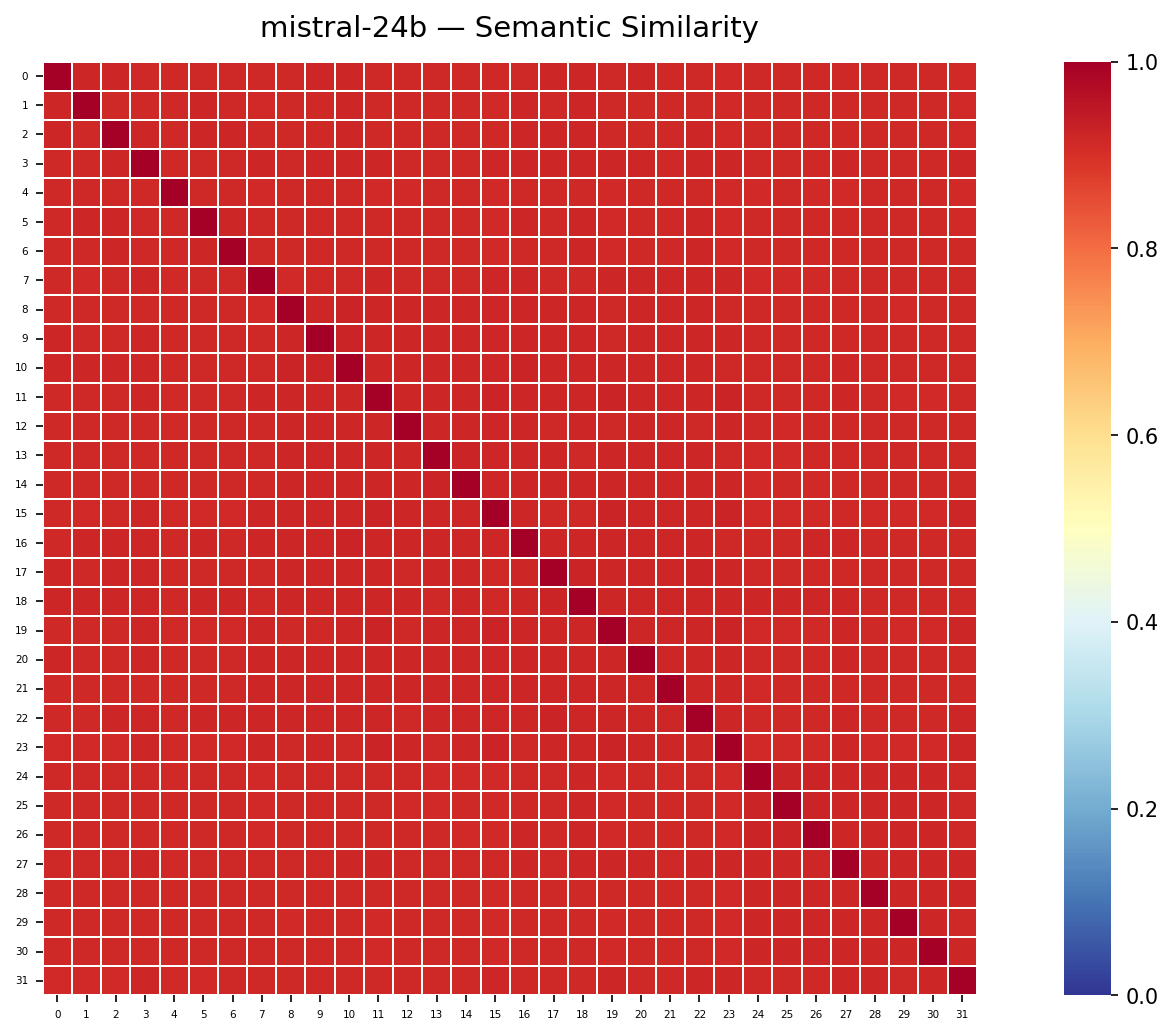}
        \caption{}
    \end{subfigure}
    \begin{subfigure}[b]{0.32\textwidth}
        \centering
        \includegraphics[width=\textwidth]{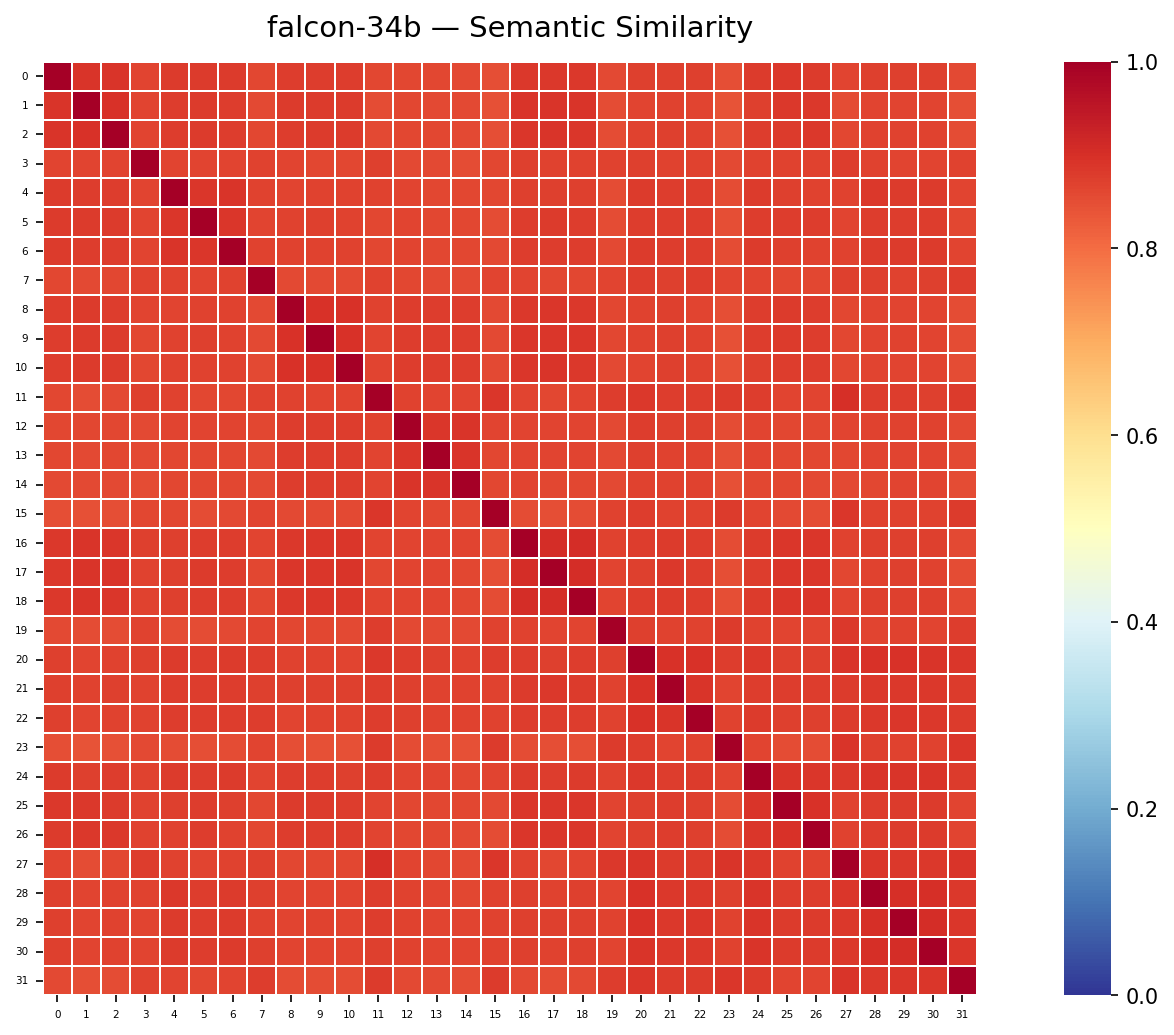}
        \caption{}
    \end{subfigure}
    \begin{subfigure}[b]{0.32\textwidth}
        \centering
        \includegraphics[width=\textwidth]{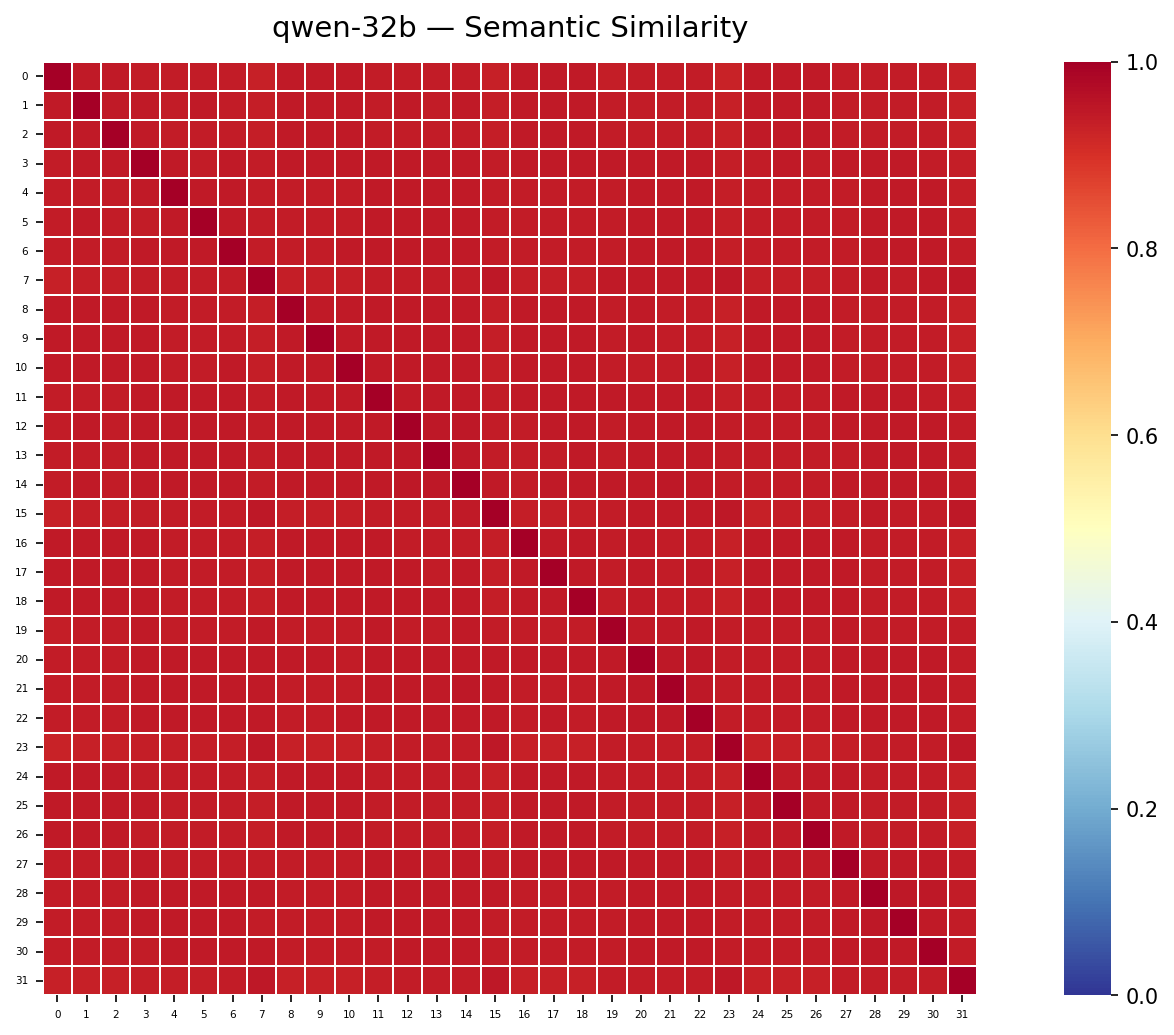}
        \caption{}
    \end{subfigure}
    \begin{subfigure}[b]{0.32\textwidth}
        \centering
        \includegraphics[width=\textwidth]{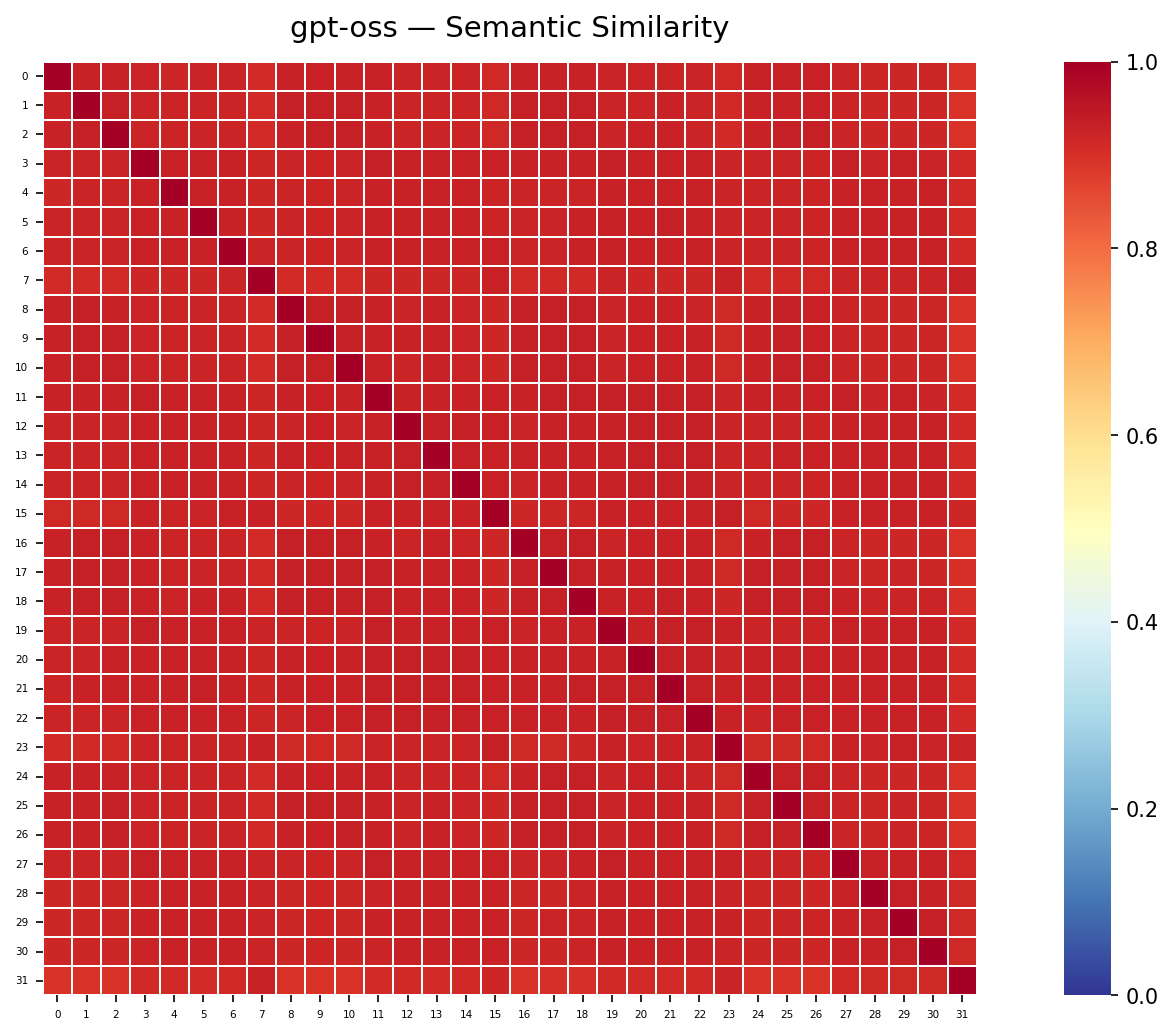}
        \caption{}
    \end{subfigure}

    \caption{Semantic similarity between text generated with different personas for the abstracts domain.}
    \label{fig:semantic-sim-abstracts}
\end{figure*}

\begin{figure*}[!ht]
    \centering
    \begin{subfigure}[b]{0.32\textwidth}
        \centering
        \includegraphics[width=\textwidth]{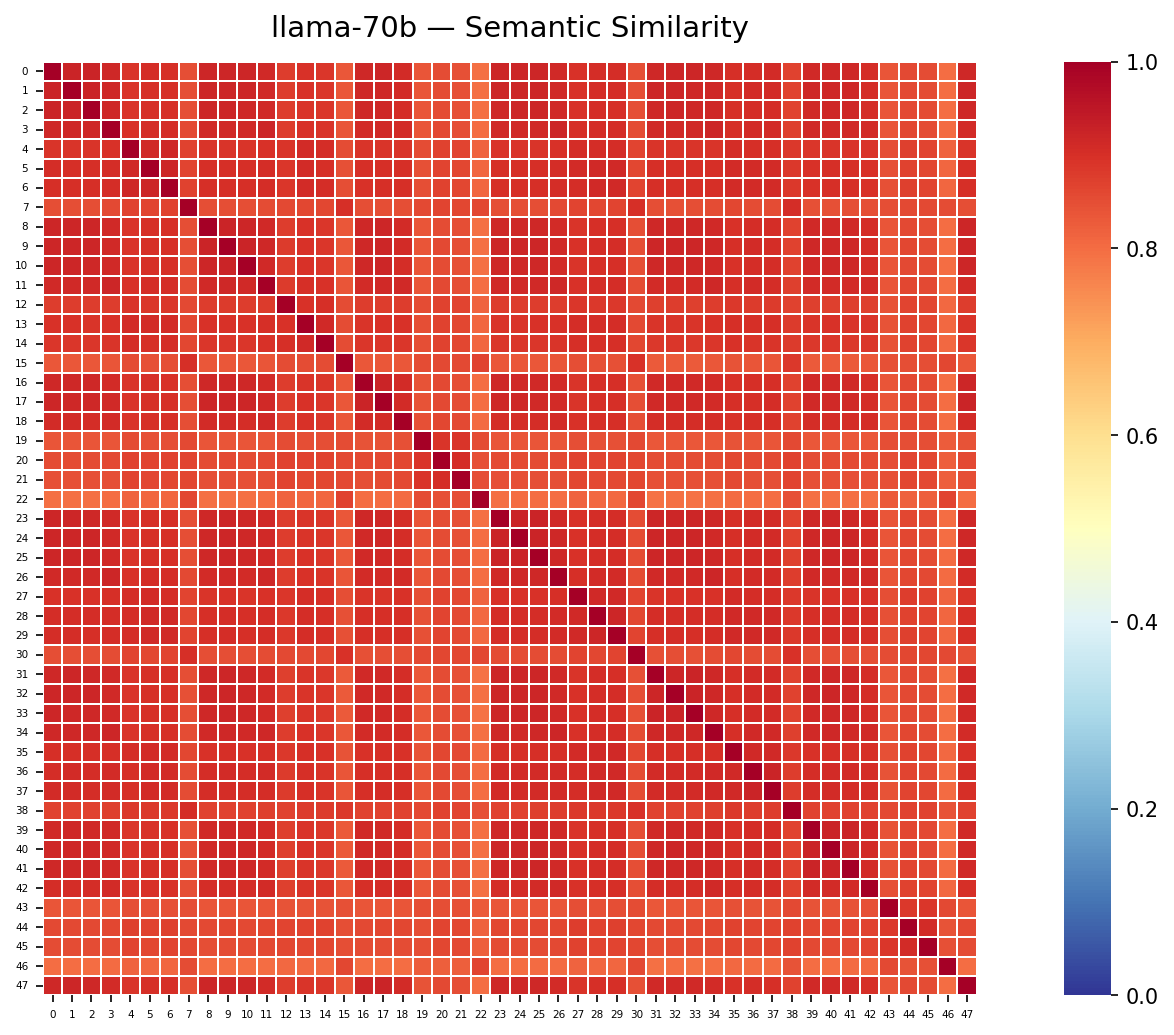}
        \caption{}
    \end{subfigure}
    \begin{subfigure}[b]{0.32\textwidth}
        \centering
        \includegraphics[width=\textwidth]{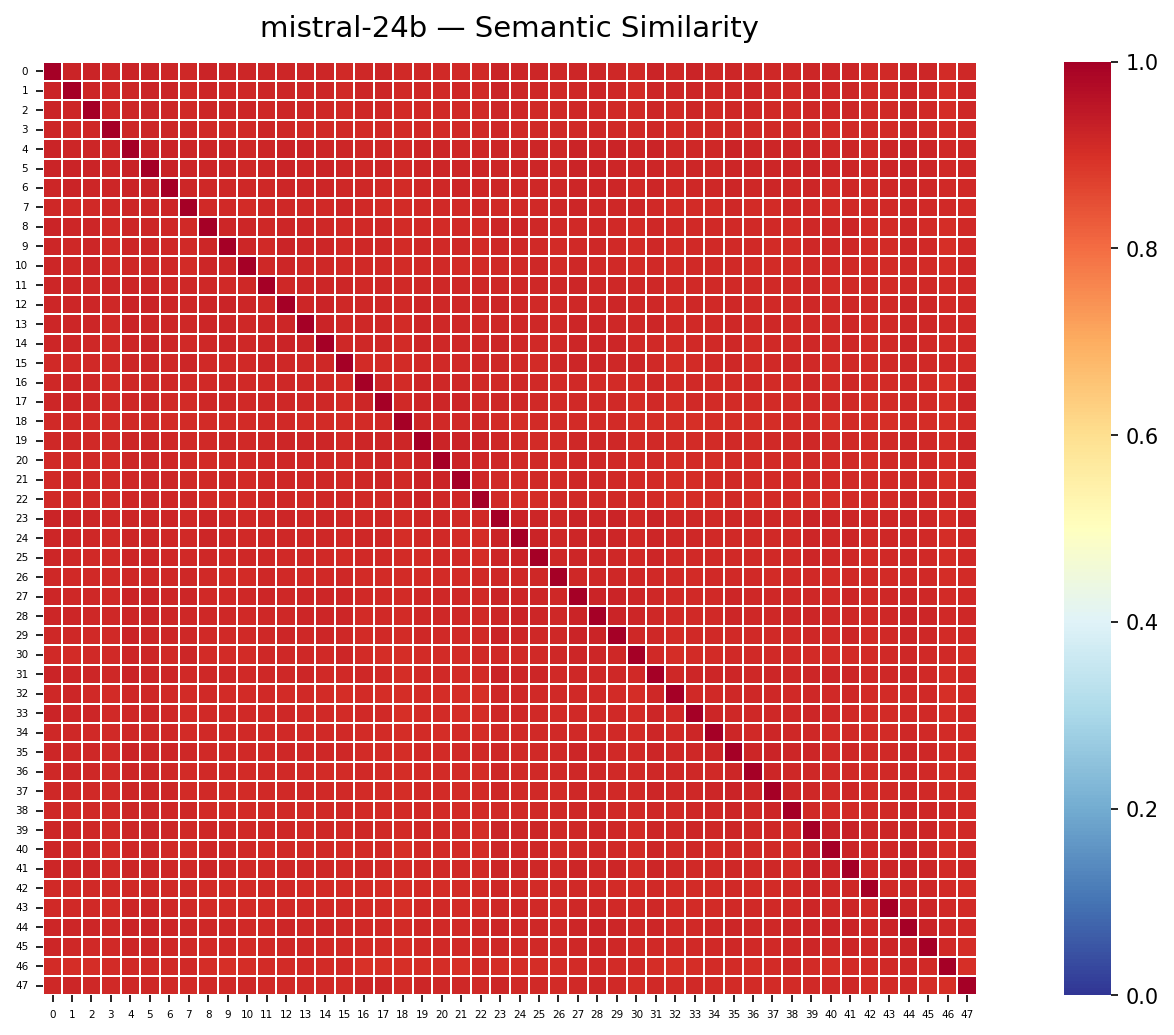}
        \caption{}
    \end{subfigure}
    \begin{subfigure}[b]{0.32\textwidth}
        \centering
        \includegraphics[width=\textwidth]{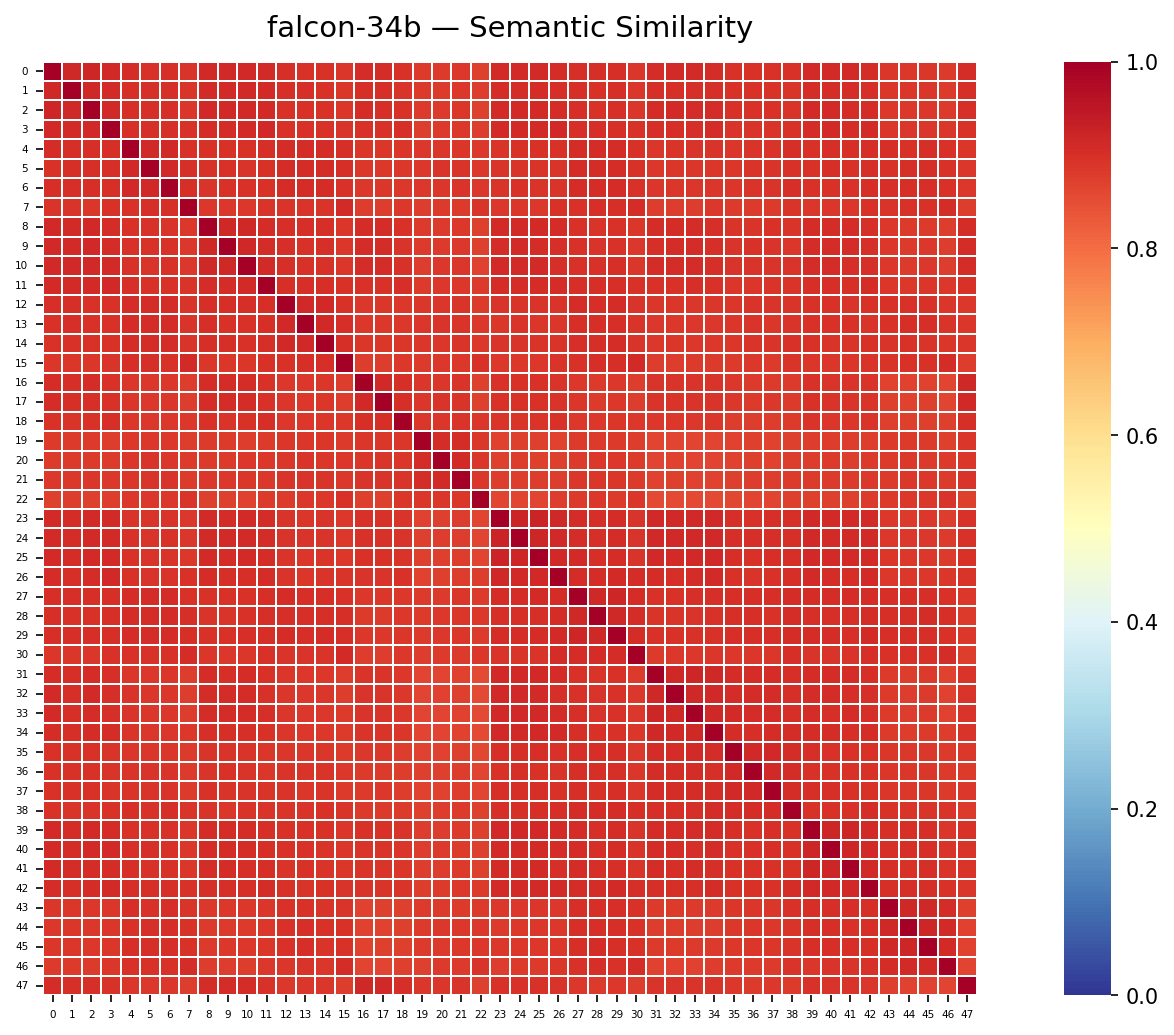}
        \caption{}
    \end{subfigure}
    \begin{subfigure}[b]{0.32\textwidth}
        \centering
        \includegraphics[width=\textwidth]{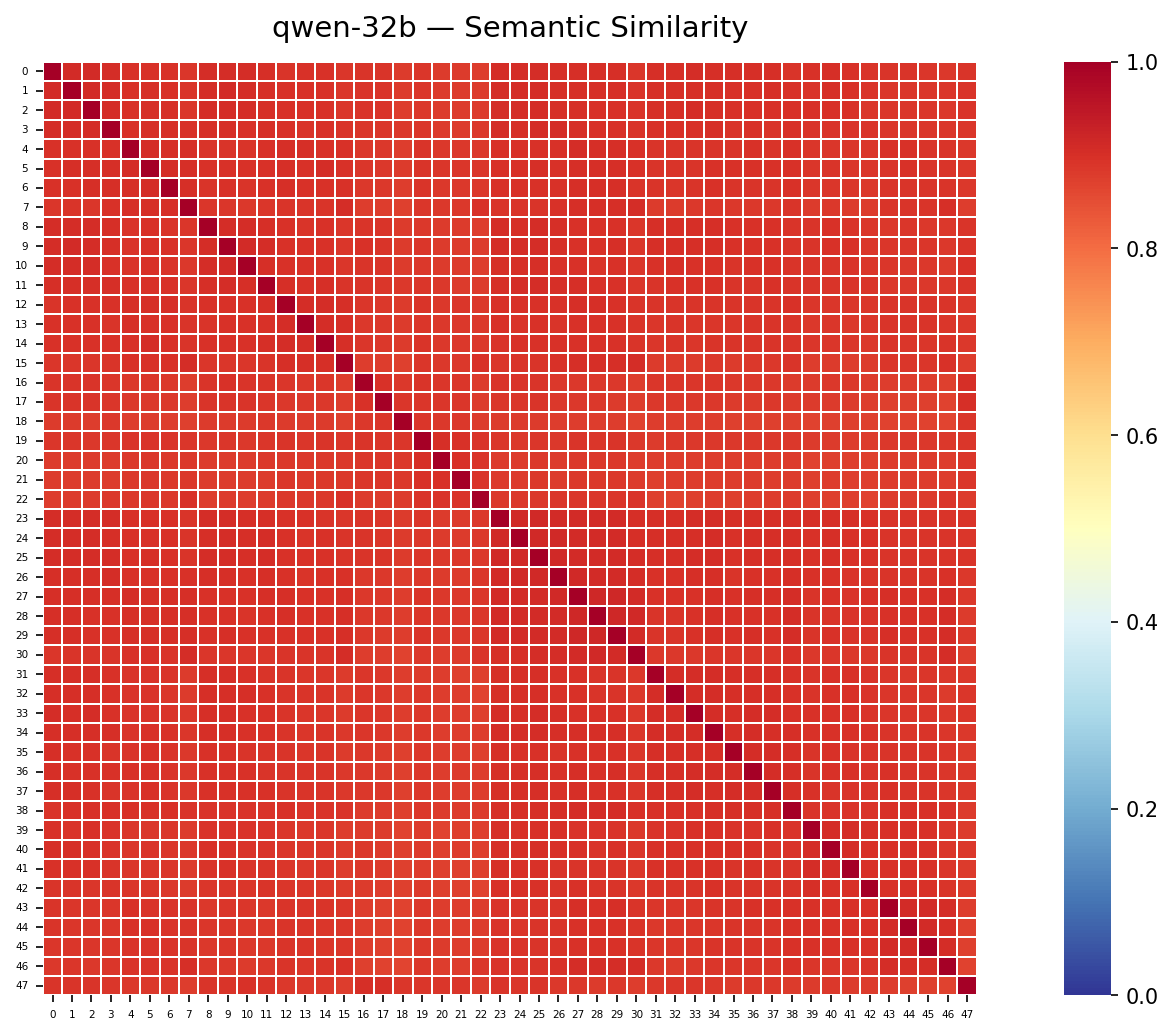}
        \caption{}
    \end{subfigure}
    \begin{subfigure}[b]{0.32\textwidth}
        \centering
        \includegraphics[width=\textwidth]{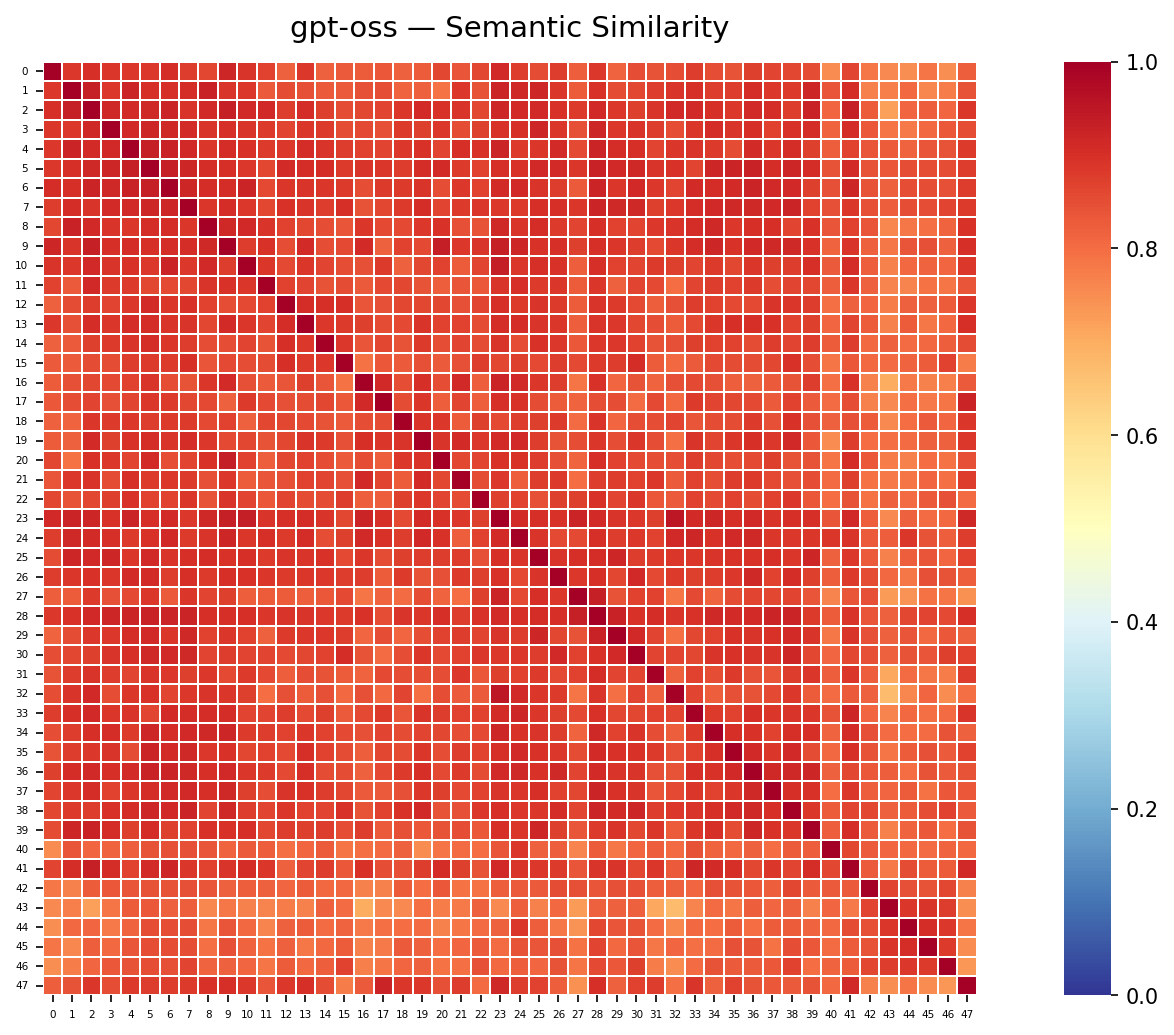}
        \caption{}
    \end{subfigure}

    \caption{Semantic similarity between text generated with different personas for the Medium domain.}
    \label{fig:semantic-sim-Medium}
\end{figure*}

\begin{figure*}[!ht]
    \centering
    \begin{subfigure}[b]{0.32\textwidth}
        \centering
        \includegraphics[width=\textwidth]{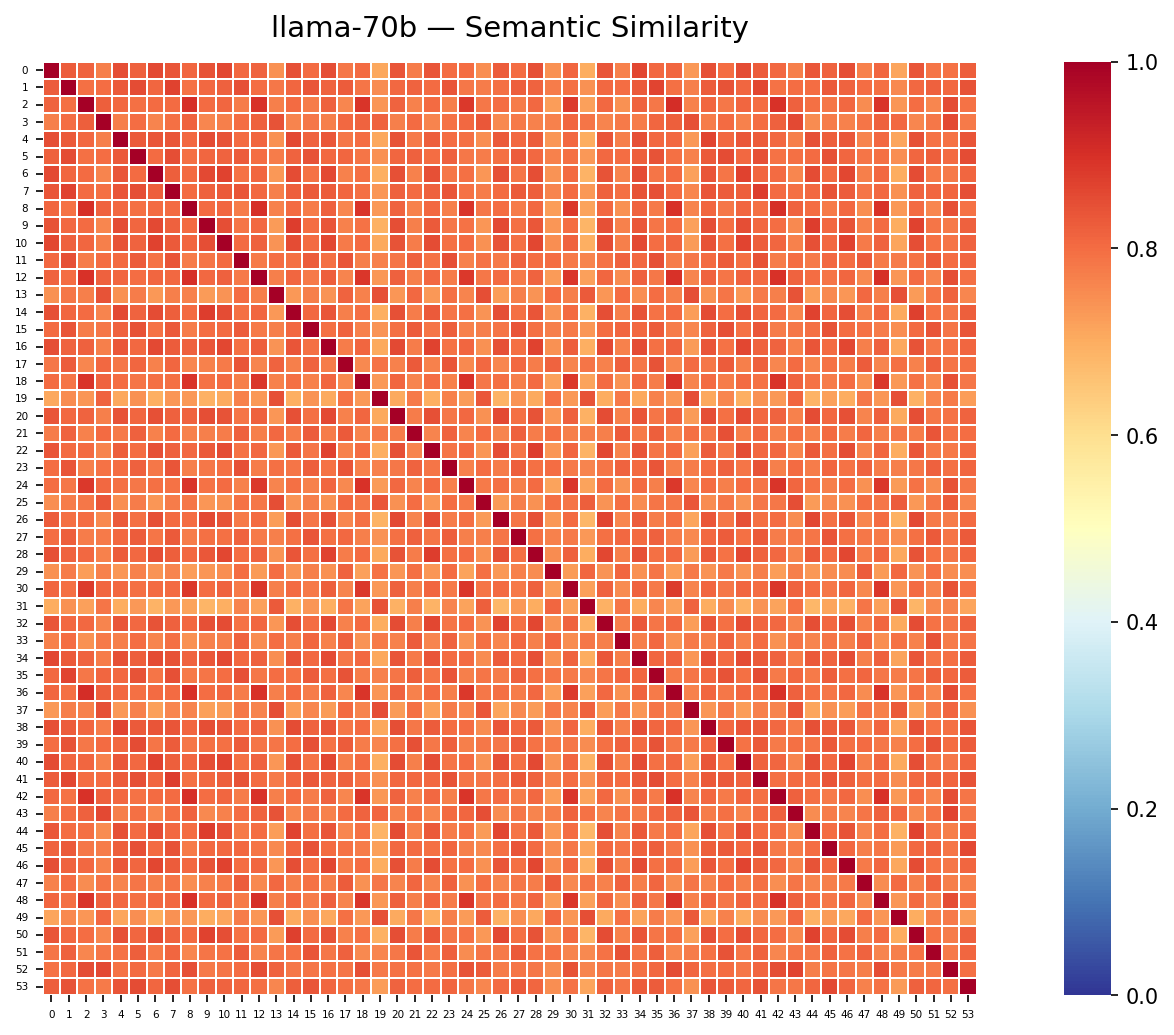}
        \caption{}
    \end{subfigure}
    \begin{subfigure}[b]{0.32\textwidth}
        \centering
        \includegraphics[width=\textwidth]{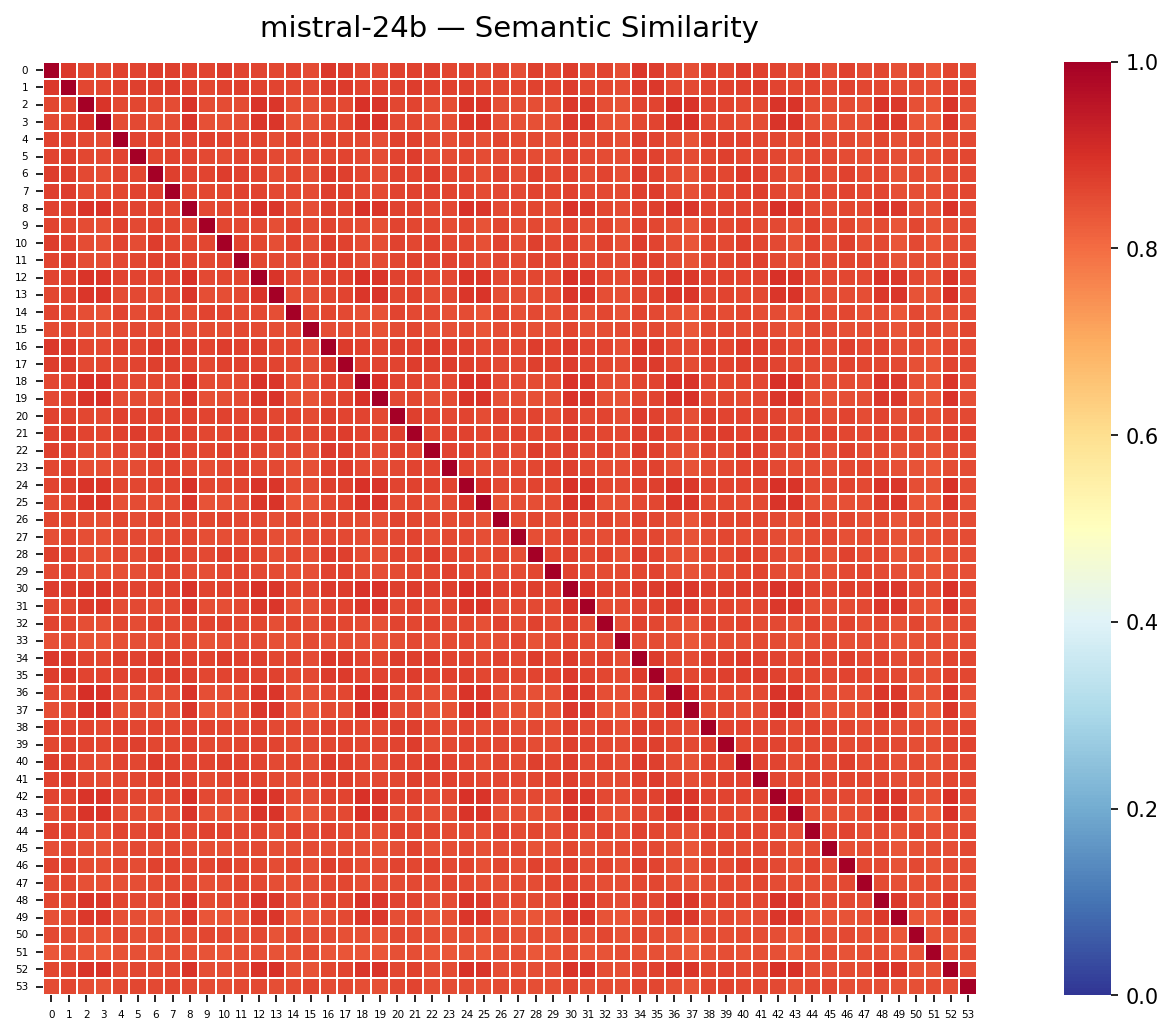}
        \caption{}
    \end{subfigure}
    \begin{subfigure}[b]{0.32\textwidth}
        \centering
        \includegraphics[width=\textwidth]{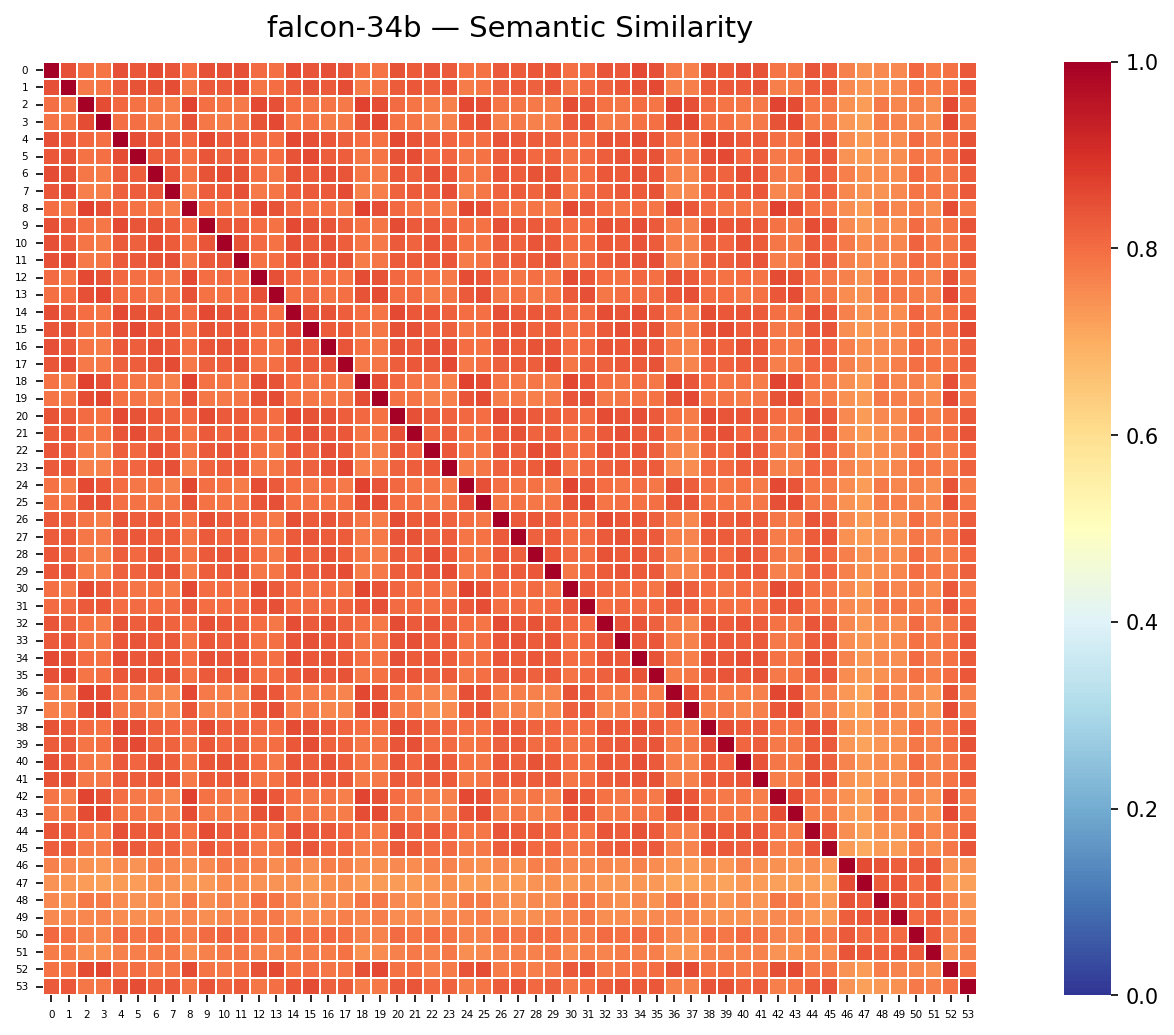}
        \caption{}
    \end{subfigure}
    \begin{subfigure}[b]{0.32\textwidth}
        \centering
        \includegraphics[width=\textwidth]{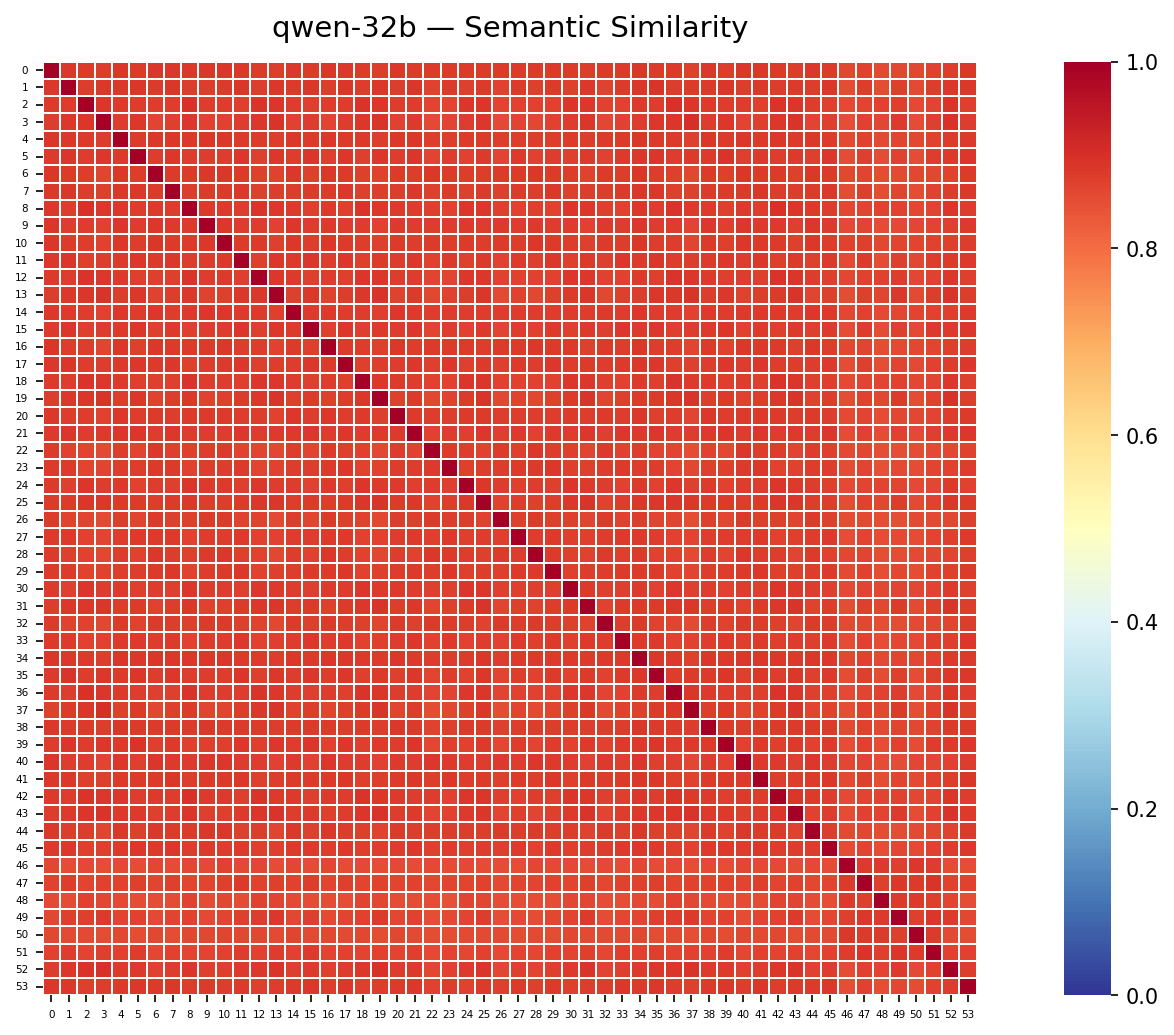}
        \caption{}
    \end{subfigure}
    \begin{subfigure}[b]{0.32\textwidth}
        \centering
        \includegraphics[width=\textwidth]{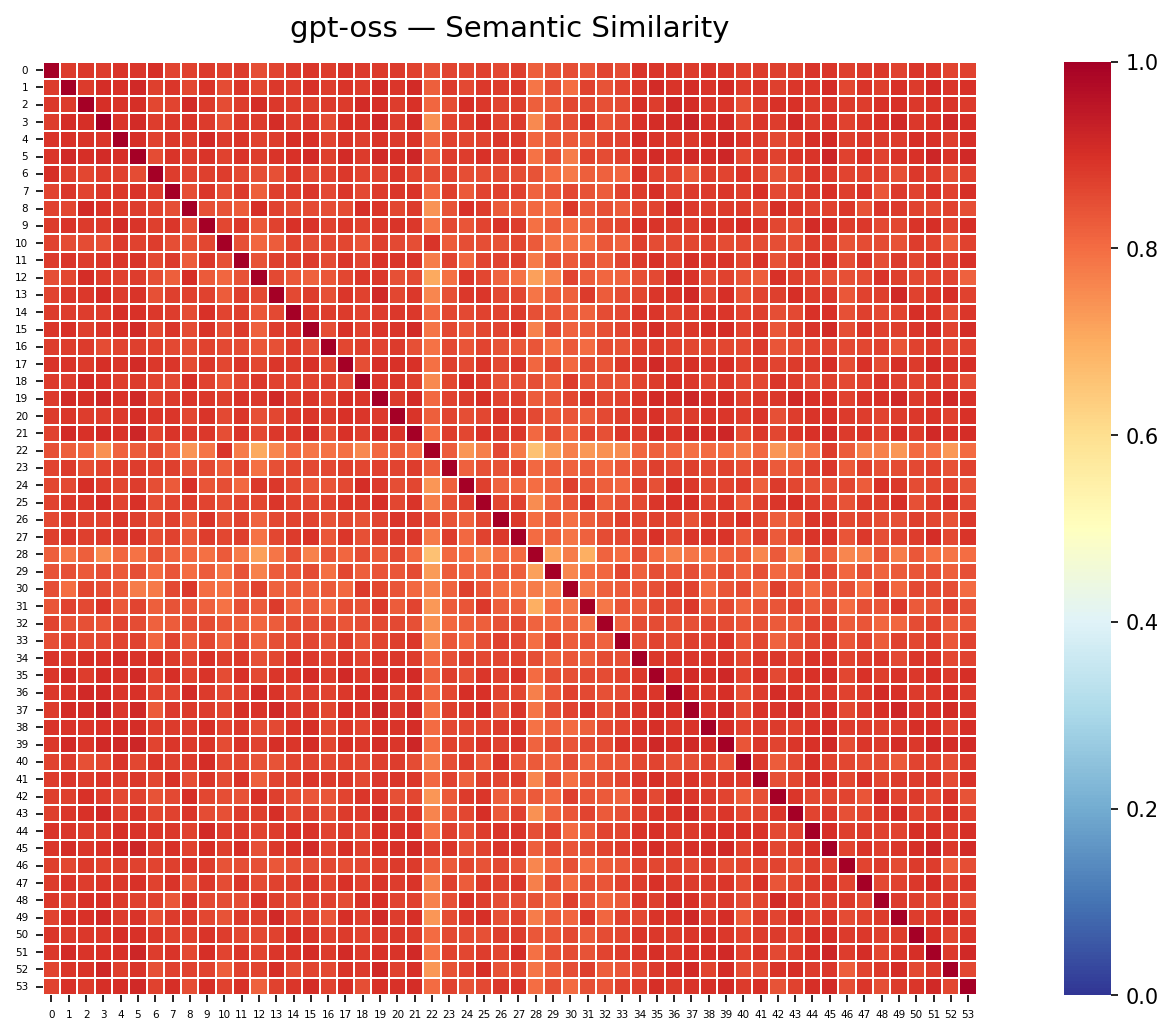}
        \caption{}
    \end{subfigure}

    \caption{Semantic similarity between text generated with different personas for the news domain.}
    \label{fig:semantic-sim-news}
\end{figure*}

To evaluate the degree of similarity between different personas, we compute the lexical and semantic similarity between the text generated with two different personas. For lexical similarity we compute Jaccard similarity between trigrams, while for semantic similarity we compute the cosine similarity between the sentence embeddings obtained with a sentence-transformer model. For every instance in SPEAR, we compute the similarity between a text generated by one persona and other texts generated by every other persona. For each model, the similarity between two personas is computed and the mean of the scores across all the rows are reported. We report the minimum and maximum similarity for each model in Table~\ref{tab:similarity}. Additionally, the semantic similarity between the personas for each domain and model are shown in Figures~\ref{fig:semantic-sim-abstracts}, \ref{fig:semantic-sim-Medium}, and \ref{fig:semantic-sim-news}.

\begin{table}[h]
    \centering
    \resizebox{\columnwidth}{!}{
    \begin{tabular}{c|cc|cc|cc}
    \toprule
        \multirow{2}{*}{\bf Model} & \multicolumn{2}{c|}{\bf Abstracts} & \multicolumn{2}{c|}{\bf Medium} & \multicolumn{2}{c}{\bf News} \\
        \cmidrule{2-7}
        & {\bf Min} & {\bf Max} & {\bf Min} & {\bf Max} & {\bf Min} & {\bf Max} \\
        \midrule
        Llama-70B & 0.016 & 0.204 & 0.015 & 0.128 & 0.011 & 0.109 \\
        Mistral-24B & 0.097 & 0.126 & 0.049 & 0.074 & 0.041 & 0.064 \\
        Falcon-34B & 0.056 & 0.157 & 0.036 & 0.083 & 0.032 & 0.061 \\
        Qwen-32B & 0.071 & 0.132 & 0.038 & 0.073 & 0.032 & 0.057 \\
        GPT-OSS-120B & 0.025 & 0.081 & 0.006 & 0.065 & 0.016 & 0.038 \\
    \bottomrule
    \end{tabular}
    }
    \caption{Similarity analysis scores for each model across domains.}
    \label{tab:similarity}
\end{table}

As seen, the text generated with different personas have overall low lexical similarity across all three domains. On the abstracts domain, the Llama-70B model generates text with some similarity for few personas, whereas, the GPT-OSS model generates the most lexically dissimilar text. For the the Medium and news domains, we have a similar observation. Mistral-24B, Falcon-34B, and Qwen-32B generate text that is lexically similar for some personas in the abstracts domain, while for the other two domains, we observe a low lexical similarity. Although most texts generated with different personas are lexically dissimilar, there is high semantic similarity between text generated with most models on the abstracts domain, as seen in Figure~\ref{fig:semantic-sim-abstracts}. Analogous to the lexical variation, we see that most LLMs generate semantically similar text for Medium and news domains with most personas. The similarity computations suggest that while different personas may generate lexically diverse text, they tend to generate semantically similar text.

\end{document}